\documentclass[11pt,letterpaper]{article}
\usepackage[T1]{fontenc}
\usepackage{lmodern}
\usepackage[margin=1.08in,headheight=14pt,footskip=29pt]{geometry}
\usepackage{amsmath,amssymb,amsthm,mathtools}
\usepackage{booktabs,array,microtype}
\usepackage{tikz}
\usepackage{enumitem}
\usepackage{fancyhdr}
\definecolor{navy}{RGB}{22,56,91}
\definecolor{deepteal}{RGB}{0,99,98}
\definecolor{rust}{RGB}{163,63,22}
\usepackage[colorlinks=true,linkcolor=navy,citecolor=deepteal,urlcolor=navy,
 pdfauthor={Yi-Ping Tang and Guan-Ju Peng},
 pdftitle={Long-Run Covariance in Federated Learning: Quadratic Invariance, Singular Limits, and Higher-Order Nonlinear Corrections},
 bookmarksnumbered=true,bookmarksopen=true,bookmarksopenlevel=1]{hyperref}
\setlist{topsep=4pt,itemsep=3pt,parsep=0pt,leftmargin=*}
\allowdisplaybreaks[1]
\numberwithin{equation}{section}
\newtheorem{theorem}{Theorem}[section]
\newtheorem{lemma}[theorem]{Lemma}
\newtheorem{proposition}[theorem]{Proposition}
\newtheorem{corollary}[theorem]{Corollary}
\theoremstyle{definition}
\newtheorem{example}[theorem]{Example}
\newtheorem{assumption}[theorem]{Assumption}
\theoremstyle{remark}

\newcommand{\R}{\mathbb R}
\newcommand{\Z}{\mathbb Z}
\newcommand{\E}{\mathbb E}
\newcommand{\cT}{\mathcal T}
\newcommand{\cB}{\mathcal B}
\newcommand{\cR}{\mathcal R}
\newcommand{\cF}{\mathcal F}
\newcommand{\FA}{\mathrm{FA}}
\newcommand{\LR}{\mathrm{LR}}
\newcommand{\st}{\mathrm{stat}}
\newcommand{\ze}{\mathrm{zero}}
\newcommand{\ind}{\mathbf{1}}
\newcommand{\avg}[1]{\langle #1\rangle}
\newcommand{\norm}[1]{\lVert #1\rVert}
\newcommand{\bignorm}[1]{\left\lVert #1\right\rVert}
\newcommand{\rone}[1]{\lvert #1\rvert_1}
\newcommand{\rw}[1]{\lvert #1\rvert_w}
\newcommand{\kb}{\mathsf B}
\newcommand{\kc}{\mathsf C}
\newcommand{\kd}{\mathsf D}
\newcommand{\ke}{\mathsf E}
\newcommand{\xa}{\bar x_T}
\newcommand{\eb}{\bar\varepsilon}
\newcommand{\di}{\delta_i}
\newcommand{\rf}{r_{\rm f}}
\newcommand{\rg}{r_\gamma}
\newcommand{\lgam}{\ell_\gamma}
\newcommand{\calS}{\mathcal S}
\newcommand{\Abar}{\bar A}
\DeclareMathOperator{\tr}{tr}
\DeclareMathOperator{\Cov}{Cov}
\DeclareMathOperator{\Var}{Var}
\DeclareMathOperator{\MSE}{MSE}
\DeclareMathOperator{\diag}{diag}
\newcommand{\dif}{\,\mathrm d}
\begin{document}
\thispagestyle{plain}
\begin{center}
{\LARGE\bfseries Long-Run Covariance in Federated Learning:\\[4pt]
Quadratic Invariance, Singular Limits, and\\[4pt] Higher-Order Nonlinear Corrections\par}
\vspace{1.1em}
{\large Yi-Ping Tang\qquad Guan-Ju Peng\par}
\vspace{.4em}
{\small Graduate Institute of Data Science and Information Computing\\
National Chung Hsing University, Taichung, Taiwan\\
\texttt{s4109053021@gmail.com}\qquad\texttt{gjpeng@email.nchu.edu.tw}\par}
\vspace{.65em}
{\small December 26, 2026}
\end{center}
\begin{abstract}
Reducing the gain in a federated control update can increase the
variance of a single server iterate while leaving the leading variance
of a time average unchanged. We study this cancellation in a
full-participation form of local exact diffusion that reduces to
SCAFFOLD at unit gain. For strongly
convex quadratic objectives, the long-run covariance is the same at
every stable positive gain with invertible local response matrices,
even when the client Hessians do not commute. As the gain tends to zero
at a sufficiently small fixed step size, the stationary law converges
to one with frozen controls whose long-run covariance can differ from
this common value. In a two-client model we compute the transition
between the two values for both stationary and zero initialization.

Nonlinear gradients can break the invariance even when all clients
have the same objective. For a strongly convex \(C^5\) objective and
independent bounded additive innovations with common covariance,
the long-run covariances at two gains bounded away from zero differ
by \(\gamma^2 K_N+O(\gamma^{5/2}/N)\) as the local step size \(\gamma\)
tends to zero, uniformly in the number \(N\) of clients. The bounded
coefficient \(NK_N\) separates the effects of fourth derivatives,
the shift in the stationary mean, and innovation skewness. Reflecting
one noise coordinate can reverse a directional variance difference
while preserving the leading mean shift.

For stationary averages over \(T\) rounds, the same coefficient
governs the difference in scaled covariances when \(T\gamma\to\infty\).
A centered Gaussian limit and a bias expansion identify the window
lengths at which variance and squared bias are comparable.
\end{abstract}
\noindent\textbf{Keywords.} Federated learning, stochastic approximation, control variates,
iterate averaging, long-run covariance, stationary bias.

\vspace{1.05em}
\begin{center}
\small
\renewcommand{\arraystretch}{1.32}
\begin{tabular*}{.98\linewidth}{@{\extracolsep{\fill}}llrl@{}}
\toprule
\textbf{Main result} & \textbf{Statement} & \textbf{Page} & \textbf{Proof}\\
\midrule
Quadratic invariance & Theorem~\ref{thm:invar}&\pageref{thm:invar}& Section~\ref{sec:quad}\\
Vanishing gain and law selection & Theorem~\ref{thm:singular}&\pageref{thm:singular}& Appendix~\ref{app:singular}\\
Crossover for two initializations & Theorem~\ref{thm:cross}&\pageref{thm:cross}& Appendix~\ref{app:cross}\\
Uniform nonlinear correction & Theorem~\ref{thm:uniform}&\pageref{thm:uniform}& Appendices~\ref{app:basic}--\ref{app:lrc}\\
Sharper error under symmetry & Theorem~\ref{thm:even}&\pageref{thm:even}& Appendix~\ref{app:even}\\
Window covariance and Gaussian limit & Theorem~\ref{thm:windows}&\pageref{thm:windows}& Appendix~\ref{app:windows}\\
Stationary bias and its gain dependence & Proposition~\ref{prop:means}&\pageref{prop:means}& Appendix~\ref{app:bias}\\
Joint mean-square error limits & Corollary~\ref{cor:scales}&\pageref{cor:scales}& Section~\ref{sec:window}\\
\bottomrule
\end{tabular*}
\end{center}
\clearpage

\section{Introduction}\label{sec:intro}

Consider a federated learning system in which each client maintains
a correction to its local gradient. At the end of each round, the server
returns the average of the local models. Each client then updates its
correction using the difference between its own model and this average.
A smaller gain in the update gives less weight to the noise in the
current round, but it also allows the effects of earlier rounds to persist. The consequences for accuracy depend on
whether the server reports its latest model or an average of successive
models.

In the two-client quadratic example of Appendix~\ref{app:onevariance},
lowering the gain from \(1\) to \(1/2\) slightly increases the
stationary variance of the server model.
Yet the variance of an average over \(T\) rounds has exactly the same
leading term at both gains. The increase at lag zero is offset by the
combined change at all other lags.

Let \(x_t^\lambda\) denote the stationary server iterate at round \(t\)
with control gain \(\lambda\). If the lag covariances are absolutely
summable, their sum is the long-run covariance
\[
 \Omega_\lambda
 =\sum_{k\in\Z}\Cov(x_0^\lambda,x_k^\lambda)
 =\lim_{T\to\infty}T\Cov\left(\frac1T\sum_{t=0}^{T-1}x_t^\lambda\right),
\]
so that \(\Omega_\lambda/T\) is the leading covariance of the
average. We study how \(\Omega_\lambda\) depends on \(\lambda\) when all
\(N\) clients take \(H\) local steps of size \(\gamma\) per round.
The recursion is a centralized form of local exact diffusion
(LED)~\cite{led} and coincides at unit gain with the full-participation
version of SCAFFOLD~\cite{scaffold} described in Section~\ref{sec:model}.

\subsection{Main results}

For quadratic losses with a common Hessian, the client corrections
cancel in each server update. Given the same initial model and noise,
all gains therefore produce the same server trajectory. With different
Hessians this pathwise identity can fail, as in the example above.
Theorem~\ref{thm:invar} shows that the equality of long-run covariances
survives for every stable positive gain for which the local response
matrices are invertible. Inverting each client's response before
averaging makes the control terms telescope over time, even for
noncommuting Hessians.

The resulting boundary term contains \(1/\lambda\). It vanishes after
normalization as \(T\to\infty\) for fixed \(\lambda>0\), but can survive
if the gain tends to zero first. At a sufficiently small fixed step
size, Theorem~\ref{thm:singular} identifies the frozen controls selected
by the stationary law as \(\lambda\downarrow0\) and computes both orders
of limits. Theorem~\ref{thm:cross} traces the transition in a two-client
model. The product \(\lambda T\) determines how much of the control
fluctuation enters the average, and the transition curve depends on
the initial state.

The quadratic argument relies on a fixed linear response over each
round. With nonlinear gradients, the cancellation can fail even when
all clients share the same smooth objective. For two gains
\(\alpha,\beta\) bounded away from zero, Theorem~\ref{thm:uniform}
shows that, as \(\gamma\downarrow0\),
\begin{equation}\label{eq:headline}
 \Delta\Omega:=\Omega_\alpha-\Omega_\beta
   =\gamma^2 K_N+O(\gamma^{5/2}/N),\qquad
 \sup_{N\ge2}N\norm{K_N}<\infty .
\end{equation}
The gain affects the spread of the local models about their mean.
For a nonlinear gradient this spread alters the average gradient
and thereby shifts the stationary mean. The shift feeds back into
the covariance through the Hessian at the new mean. A separate
contribution depends on the third moments of the noise. In
Example~\ref{ex:skew}, reflecting one noise coordinate leaves the
leading mean shift unchanged but reverses the sign of a directional
covariance difference.

The scale of the remainder in \eqref{eq:headline} matters because
\(K_N\) itself is \(O(1/N)\). A bound of \(o(\gamma^2)\) for each
fixed \(N\) could obscure the entire effect as \(N\) grows. We recover
the factor \(1/N\) by tracking how a single innovation affects the
difference between the two server trajectories. Weighting these
estimates by the lag determines how long a stationary window must
be for the expansion to describe its covariance.

Averaging preserves the stationary mean, so even a small change in bias
can eventually outweigh a change in variance. Theorem~\ref{thm:windows}
and Corollary~\ref{cor:scales} locate this balance as the step size,
client count, and window length vary together. In the example of
Figure~\ref{fig:retune}, reducing the gain improves the limiting
mean-square error at a common step size, while reducing the step size
at unit gain improves it further.

\subsection{Relation to prior work}\label{sec:prior}

The accuracy of a single server iterate has been studied through
convergence rates for federated methods with local updates~\cite{fedavg,luo} and through the stationary behavior of stochastic
SCAFFOLD~\cite{mangold,mangoldquad}. The control variates in
SCAFFOLD~\cite{scaffold} correct client drift, and the gain in
centralized LED~\cite{led} lets us vary the rate of that correction.
For a time average, the additional quantity to determine is the sum
of the covariances across distinct rounds. The two-client example shows why the
marginal variance alone cannot predict the effect of the gain on the
average.

At a constant step size the same average also retains a bias.
Expansions for FedAvg separate the contributions of gradient noise
and client heterogeneity~\cite{mangoldfa}. For SCAFFOLD at unit gain,
Tang and Peng~\cite{tp} isolate the contribution of the controls to a
second-order bias that persists as \(N\) grows. Our covariance calculation
requires the change in that bias between two gains at the same \(N\).
The \(O(\gamma^2/N+\gamma^3)\) error in each individual expansion can
absorb the finite-\(N\) correction. Coupling the two recursions lets us
cancel their common bias before estimating the remainder.

The analysis of temporal averages builds on averaged stochastic
approximation~\cite{pj}. For constant steps, Markov chain methods give
moment expansions for averages of stochastic gradient descent
iterates~\cite{ddb}, and linear models admit explicit covariance
formulas with corrections for random coefficients~\cite{mou}.
The nonlinear time series approach of Li et al.~\cite{li} relates
long-run covariance to the influence of past innovations. We apply
the input replacement method of Wu~\cite{wu} and Li et al.~\cite{li}
to the coupled difference, so the error bound reflects the size of
the change between gains.

The relevant averaging horizon depends on which component evolves
more slowly. This issue also arises in the analysis of averaging for
linear two-timescale recursions~\cite{kwon} and of bias in nonlinear
ones~\cite{lamouri,madhu}. Here the controls become slow as the gain
vanishes at a fixed step size. At a fixed positive gain, it is the
server that becomes slow as the step size vanishes. In this latter
regime our window limit connects the fluctuations of a stationary
iterate to those of a long average. Related Gaussian approximations
cover stationary marginals~\cite{chen,wang} and federated linear
recursions~\cite{levin}, and a functional central limit theorem is
available for averaged Local SGD~\cite{localclt}. In our setting both
gains have the same leading Gaussian limit, so the difference in
\eqref{eq:headline} appears only at higher order.

\section{The recursion and the quantities of interest}\label{sec:model}

Client \(c\) has objective \(f_c\colon\R^d\to\R\) and gradient
\(g_c=\nabla f_c\). We write \(\avg{u_c}=N^{-1}\sum_{c=1}^N u_c\)
for an average over the \(N\ge2\) clients and let \(x^\star\) minimize
\(\avg{f_c(x)}\). In round \(t\), all clients start at the server model
\(x_t\) and take \(H\ge2\) local steps of size \(\gamma>0\). Each holds
its gradient correction \(\xi_{c,t}\) fixed until the server returns
the average of the endpoints. With a unit server step and control
gain \(\lambda\in[0,1]\), this gives
\begin{equation}\label{eq:map}
\begin{aligned}
 \theta_{c,t,0}&=x_t,\\
 \theta_{c,t,h+1}&=\theta_{c,t,h}
    -\gamma\{g_c(\theta_{c,t,h})+\xi_{c,t}+\varepsilon_{c,t,h+1}\},
       &&0\le h<H,\\
 x_{t+1}&=\avg{\theta_{c,t,H}},\\
 \xi_{c,t+1}&=\xi_{c,t}+\frac{\lambda}{\gamma H}
                 (\theta_{c,t,H}-x_{t+1}).
\end{aligned}
\end{equation}
The endpoint deviations in the last line sum to zero, so the initial
constraint \(\avg{\xi_{c,0}}=0\) implies \(\avg{\xi_{c,t}}=0\) at every
round. Both \(\gamma\) and \(\lambda\) are fixed within a run.
At \(\lambda=0\) the controls remain at their initial values.
We reserve \(\FA\) for the special case in which they are all zero,
so that the recursion reduces to FedAvg with the server model as its
only state.

At unit gain, identify \(\xi_c=c_{\rm server}-c_c\) in
SCAFFOLD~\cite{scaffold}, with \(c_{\rm server}\) equal to the average
client control. Subtracting the option-II client update from its
average gives the last line of \eqref{eq:map}. For general
\(\lambda>0\) the same line follows from the centralized LED
recursion~\cite[Appendix D, Algorithm 2]{led} with local and server
steps \(\gamma\) and \(1\), correction coefficient \(\lambda/H\), and
\(y_c=(\gamma H/\lambda)\xi_c\). In these variables the local correction
is \(\gamma\xi_c\) and \(y_c\) changes by the endpoint deviation.

\begin{assumption}[Innovations]\label{as:noise}
The random vectors \(\varepsilon_{c,t,j}\), indexed by client, round, and
local step, are mutually independent, and each round's array is independent
of the state at its start. The law of \(\varepsilon_{c,t,j}\) may depend
on \(N\) and \(c\) but is fixed across rounds, local steps, step sizes,
and gains. For all \(N,c,t,j\) we have
\[
 \E\varepsilon_{c,t,j}=0,\qquad
 \Cov(\varepsilon_{c,t,j})=C\succeq0,\qquad
 \norm{\varepsilon_{c,t,j}}\le K_\varepsilon\quad\text{almost surely}.
\]
Both \(C\) and \(K_\varepsilon\) are common to all clients and client counts.
\end{assumption}

To compare gains \(\alpha\) and \(\beta\), we use the same objectives,
\(\gamma\), \(N\), \(H\), and innovation laws, and write
\(\Delta U=U^\alpha-U^\beta\). For stationary comparisons both
recursions use the same two-sided array of innovations, \(t\in\Z\).
The coordinates of an innovation may be dependent. In the coupling
arguments of Appendix~\ref{app:influence} we therefore replace a
whole vector at a time.

\paragraph{Stationary and averaged errors.}
For jointly stationary vector processes \(U,V\), write
\[
 C_{UV}(k)=\E[(U_0-\E U_0)(V_k-\E V_k)^\top],\qquad
 \calS(U,V)=\sum_{k\in\Z} C_{UV}(k)
\]
whenever the sum is absolutely convergent. We then have
\(\calS(V,U)=\calS(U,V)^\top\). Define
\begin{equation}\label{eq:targets}
 b_\lambda=\E x_t^\lambda-x^\star,\quad
 \Omega_\lambda=\calS(x^\lambda,x^\lambda),\quad
 \xa^\lambda=\frac1T\sum_{t=0}^{T-1}x_t^\lambda,\quad
 \MSE_\lambda(T)=\E\norm{\xa^\lambda-x^\star}^2 .
\end{equation}
In a stationary window, each lag \(k\) occurs in \((T-|k|)_+\)
ordered pairs of observations, while every observation has the same
mean. Writing \(C_\lambda(k)=C_{x^\lambda x^\lambda}(k)\), we obtain
\begin{align}
 T\Cov(\xa^\lambda)
   &=\sum_{k\in\Z}(1-|k|/T)_+ C_\lambda(k),\label{eq:bartlett}\\
 \MSE_\lambda(T)&=\norm{b_\lambda}^2+\tr\Cov(\xa^\lambda).\label{eq:mse}
\end{align}
The weight of lag \(k\) in \eqref{eq:bartlett} differs from one by at
most \(|k|/T\), including at lags outside the window. The error in
approximating \(T\Cov(\xa^\lambda)\) by \(\Omega_\lambda\) is therefore
at most \(T^{-1}\sum_k|k|\norm{C_\lambda(k)}\).
Theorem~\ref{thm:uniform} bounds the corresponding weighted sum for
\(\Delta C(k)\) directly, preserving cancellations that would be lost
by estimating the two errors separately.

Throughout, vector norms are Euclidean and matrix norms are operator
or Frobenius norms in fixed dimension. For random vectors or matrices
we use \(\norm{U}_{L^p}=(\E\norm{U}^p)^{1/p}\), with the essential
supremum for \(p=\infty\). Constants denoted by \(K\) may change from
line to line.

\section{Quadratic invariance and the zero-gain limit}\label{sec:quad}

We first fix \(N\) and the step size \(\gamma\), and allow the Hessians
to differ across clients. Let \(f_c(x)=x^\top A_c x/2+a_c^\top x\),
where \(A_c\) is symmetric and \(\mu I\preceq A_c\preceq LI\) for
\(0<\mu\le L\). With \(\Abar=\avg{A_c}\) the minimizer is
\(x^\star=-\Abar^{-1}\avg{a_c}\). For one round we use the notation
\begin{equation}\label{eq:local}
 P_c=I-\gamma A_c,\quad \mathcal D_c=\gamma\sum_{h=0}^{H-1}P_c^h,\quad
 W_c=\gamma^2\sum_{h=0}^{H-1}P_c^h C(P_c^h)^\top,\quad R=\avg{P_c^H}
\end{equation}
Since the correction is held fixed for \(H\) steps, its contribution
to the local endpoint is \(-\mathcal D_c\xi_{c,t}\). With a common
Hessian this term averages to zero in every round, so the server paths
coincide across gains for a common initial model and common noise.
With different Hessians the weighted sum can be nonzero. The key
observation is that each \(\mathcal D_c\) is symmetric and satisfies
\(\mathcal D_c A_c=I-P_c^H\), independently of whether the Hessians
commute.

\begin{theorem}[Positive-gain invariance]\label{thm:invar}
Under Assumption~\ref{as:noise}, suppose \(0<\lambda\le1\), every \(\mathcal D_c\)
is invertible, and the linear part of the round map on the zero-sum state
space has spectral radius less than one. The unique stationary law has
\(\E x_t=x^\star\), and
\begin{equation}\label{eq:omega+}
 \Omega_\lambda=\Omega_+
 =\Abar^{-1}\left(\frac1{N^2}\sum_{c=1}^N \mathcal D_c^{-1}W_c\mathcal D_c^{-1}\right)
   \Abar^{-1}.
\end{equation}
For any fixed deterministic zero-sum start or a stationary start,
\(T\Cov(\xa^\lambda)\to\Omega_+\). A sufficient domain for all positive gains
is obtained by putting \(J_0=LH(H-1)/2,\ w_0=2J_0/\mu\) and taking
\begin{equation}\label{eq:stable}
 0<\gamma\le\min\{1,\,1/L,\, [2L(H-1+2w_0)]^{-1}\}.
\end{equation}
\end{theorem}

\begin{proof}
Unrolling the \(H\) local steps yields
\begin{equation}\label{eq:unroll}
 \theta_{c,t,H}-x_t=-\mathcal D_c(A_c x_t+a_c+\xi_{c,t})+\omega_{c,t},
 \qquad \omega_{c,t}=-\gamma\sum_{j=1}^HP_c^{H-j}\varepsilon_{c,t,j}.
\end{equation}
The vectors \(\omega_{c,t}\) are independent across clients and rounds,
with covariance \(W_c\). To remove the client-dependent weights from
the controls, we multiply \eqref{eq:unroll} by \(\mathcal D_c^{-1}\)
before averaging. On the left, the control update in \eqref{eq:map}
expresses the endpoint displacement as
\(\nabla_t x+(\gamma H/\lambda)\nabla_t\xi_c\), where
\(\nabla_t u=u_{t+1}-u_t\). On the right, the controls now sum to
zero. Hence
\begin{equation}\label{eq:boundary}
 \Abar(x_t-x^\star)=u_t-\nabla_t\mathcal Z,\quad
 u_t=\avg{\mathcal D_c^{-1}\omega_{c,t}},\quad
 \mathcal Z_t=\avg{\mathcal D_c^{-1}}x_t+\frac{\gamma H}{\lambda}\avg{\mathcal D_c^{-1}\xi_{c,t}} .
\end{equation}
Schur stability gives a unique stationary solution as a linear filter
of past innovations. Geometric decay of the filter coefficients gives
absolute summability of the lag covariances and bounded second moments
from either start. In stationarity, taking expectations in
\eqref{eq:boundary} therefore yields \(\E x_t=x^\star\).

Summing \eqref{eq:boundary} from \(0\) to \(T-1\) and dividing by
\(\sqrt T\) confines all dependence on the gain to
\((\mathcal Z_T-\mathcal Z_0)/\sqrt T\). At any fixed positive gain
this term tends to zero in \(L^2\). The remaining normalized sum of
independent \(u_t\)'s has covariance \(\Cov(u_0)\), which gives
\eqref{eq:omega+} by symmetry of \(\Abar\) and the \(\mathcal D_c\).
Finally, under \eqref{eq:stable}, Lemma~\ref{lem:contract} gives Schur
stability and \(P_c\succeq0\) implies \(\mathcal D_c\succ0\).
\end{proof}

\subsection{The law selected by vanishing refresh}

The factor \(1/\lambda\) in \(\mathcal Z_t\) prevents us from setting
\(\lambda=0\) in \eqref{eq:boundary}. Instead, fix deterministic
zero-sum controls \(\xi_c^0\) and average \eqref{eq:unroll} directly.
The resulting server recursion has linear part \(R\), intercept
\(-\avg{\mathcal D_c(a_c+\xi_c^0)}\), and innovation
\(\bar\omega_t=\avg{\omega_{c,t}}\). If \(R\) is Schur stable, its
stationary mean and long-run covariance are
\begin{equation}\label{eq:omega0}
 m_0=-(I-R)^{-1}\avg{\mathcal D_c(a_c+\xi_c^0)},\quad
 \Omega_0=(I-R)^{-1}\left(\frac1{N^2}\sum_c W_c\right)(I-R)^{-1}.
\end{equation}
The covariance formula follows from summing
\((I-R)(x_t-m_0)=\bar\omega_t-\nabla_t x\) from either start.
Different deterministic choices of the frozen controls can thus
give different means but the same \(\Omega_0\). Randomizing the
controls can introduce a nondecaying covariance through the random
conditional mean. The comparison with positive gains therefore hinges
on which frozen law the stationary dynamics select as \(\lambda\downarrow0\).

\begin{theorem}[Law selection and order of limits]\label{thm:singular}
Fix the quadratic data and a step satisfying \eqref{eq:stable}.
Let \(\xi_c^\star=-g_c(x^\star)\), let \(\pi_\lambda\) be the stationary
joint law at positive gain, and let \(\pi^\star_{\rm fr}\) be the stationary
server law with controls fixed at \(\xi^\star\). As \(\lambda\downarrow0\),
\begin{equation}\label{eq:selection}
 \E_{\pi_\lambda}\norm{\xi_c-\xi_c^\star}^2=O(\lambda),\qquad
 W_2(\pi_\lambda,\pi^\star_{\rm fr}\otimes\delta_{\xi^\star})
       =O(\sqrt\lambda),
\end{equation}
where \(W_2\) is the quadratic Wasserstein distance. From a deterministic
zero-sum state fixed as \(\lambda\) varies, or with each process stationary,
\begin{equation}\label{eq:order}
 \lim_{\lambda\downarrow0}\lim_{T\to\infty}T\Cov(\xa^\lambda)=\Omega_+,
 \qquad
 \lim_{T\to\infty}\lim_{\lambda\downarrow0}T\Cov(\xa^\lambda)=\Omega_0.
\end{equation}
For stationary starts, \(T\Cov(\xa^\lambda)\to\Omega_+\) also holds along
every joint limit with \(\lambda\downarrow0\) and \(\lambda T\to\infty\).
\end{theorem}

For the selected controls \(\xi^\star\), \eqref{eq:omega0} gives
\(m_0=x^\star\), so the two limits agree on the mean. The source of
the discrepancy in covariance is the duration of a control fluctuation.
Its typical size is at most of order \(\sqrt\lambda\), but it can
persist for order \(1/\lambda\) rounds. The sum of its lag covariances
can thus stay of order one even as each fixed-lag contribution tends
to zero. Appendix~\ref{app:singular} separates this slow component
from the server dynamics.

\subsection{Two initializations on the transition scale}

A two-client model makes the transition at \(T\asymp1/\lambda\)
explicit. Take \(d=1,\ N=H=2,\ A_1=1,\ A_2=3,\ a_1=a_2=0,\ \gamma=1/4\),
and \(C=1\).
For \(Z_t=(x_t,\xi_{1,t})^\top\) and
\(n_t=(\omega_{1,t}-\omega_{2,t})/(2\gamma H)\), we have
\(Z_{t+1}=F_\lambda Z_t+(\bar\omega_t,\lambda n_t)^\top\), where
\begin{equation}\label{eq:benchmark}
 F_\lambda=\begin{pmatrix}5/16&-1/16\\\lambda/2&1-3\lambda/4\end{pmatrix},
 \qquad Q_\lambda=\Cov\binom{\bar\omega_t}{\lambda n_t}
 =\begin{pmatrix}21/512&\lambda/64\\\lambda/64&21\lambda^2/128\end{pmatrix}.
\end{equation}
Both updates use the same endpoints, which accounts for the
off-diagonal terms in \(Q_\lambda\). Since \(\gamma=1/4\) lies outside \eqref{eq:stable},
we check the three Jury quantities directly. The values of
\(1-\tr F_\lambda+\det F_\lambda\), \(1+\tr F_\lambda+\det F_\lambda\),
and \(1-\det F_\lambda\) are respectively \(35\lambda/64\),
\((168-61\lambda)/64\), and \((44+13\lambda)/64\), all positive
for \(0<\lambda\le1\). Substitution in \eqref{eq:omega+} and
\eqref{eq:omega0} gives
\[
 \Omega_+=\frac{729}{9800}\approx0.07439,\qquad
 \Omega_0=\frac{21}{242}\approx0.08678.
\]

\begin{theorem}[Explicit crossover]\label{thm:cross}
For the recursion in \eqref{eq:benchmark}, let \(\lambda\downarrow0\), \(T\to\infty\),
and \(\lambda T\to s\in[0,\infty]\). Put \(\vartheta=35s/44\) and
\(g_0(x)=(1-e^{-x})/x\), using continuous endpoint values. For a stationary
start and for \(Z_0=0\), respectively, \(T\Var(\xa^\lambda)\) converges to
\begin{equation}\label{eq:curves}
 \begin{aligned}
  \Phi_{\st}(s)&=\frac{729}{9800}+\frac{14691}{1185800}\,g_0(\vartheta),\\
  \Phi_{\ze}(s)&=\Phi_{\st}(s)-\frac{3229}{1185800}\,
                  \frac{(1-e^{-\vartheta})^2}{2\vartheta}.
 \end{aligned}
\end{equation}
Both curves decrease strictly from \(\Omega_0\) to \(\Omega_+\), with
\(\Omega_+<\Phi_{\ze}(s)<\Phi_{\st}(s)<\Omega_0\) for \(0<s<\infty\).
For either start, convergence to \(\Omega_+\) in this joint limit is
equivalent to \(\lambda T\to\infty\). For \(\lambda T\le M<\infty\)
the error at \(s=\lambda T\) is at most
\(K_M(\lambda\sqrt T+T^{-1/2}+\lambda+T^{-1})\) for small \(\lambda\).
\end{theorem}

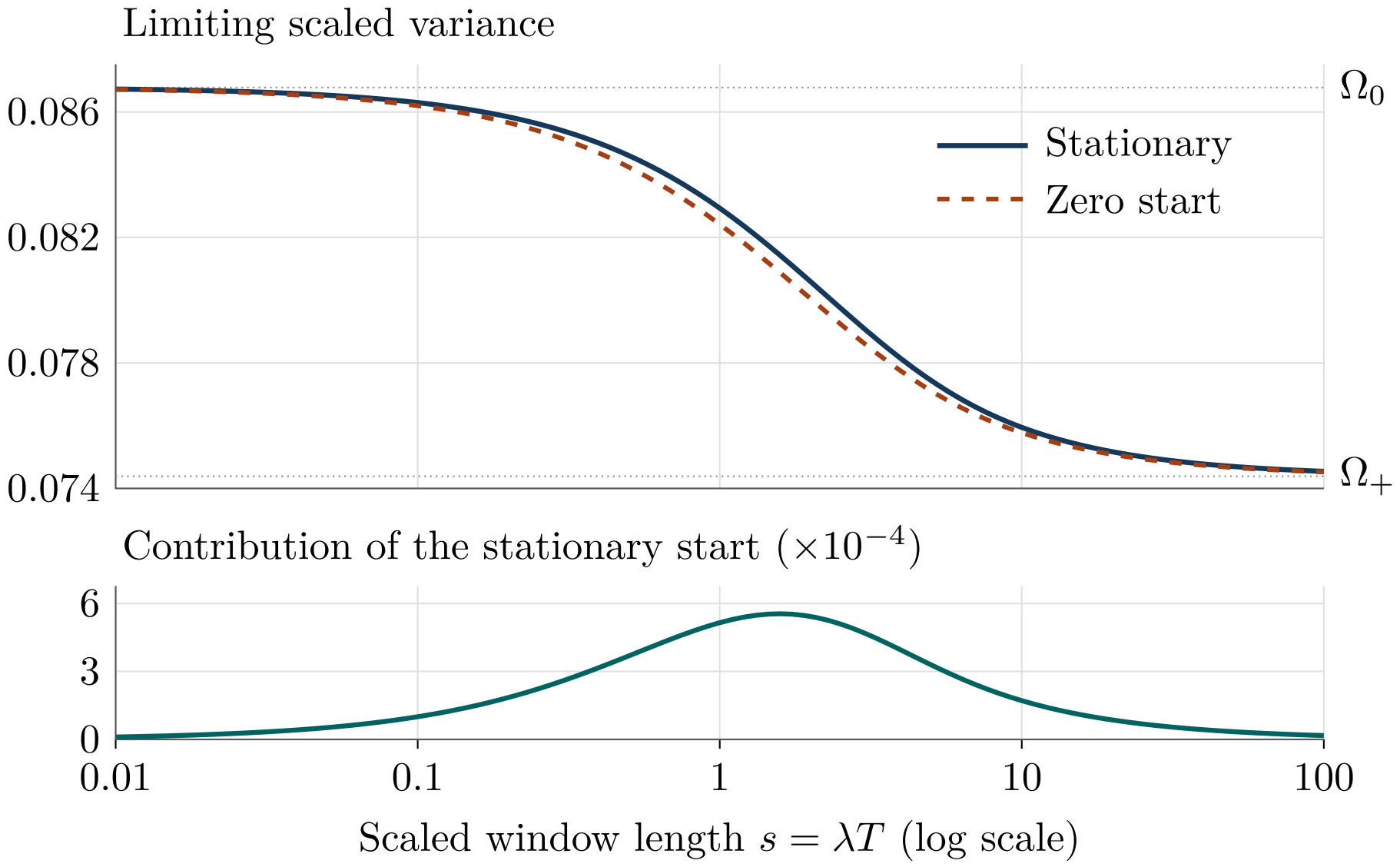
\begin{figure}[!ht]
\centering
\begin{tikzpicture}[x=2.6cm,y=1cm,font=\small]
 \foreach \x/\lab in {0/{0.01},1/{0.1},2/1,3/10,4/100}{
   \draw[black!12] (\x,0)--(\x,3.65) (\x,-2.16)--(\x,-.84);
   \draw (\x,-2.16)--+(0,-.08) node[below] {\(\lab\)};
 }
 \foreach \y/\lab in {0/0.074,1.08/0.078,2.16/0.082,3.24/0.086}{
   \draw[black!12] (0,\y)--(4,\y);
   \node[left] at (0,\y) {\(\lab\)};
 }
 \draw[black!65] (0,3.65)--(0,0)--(4,0);
 \draw[black!45,densely dotted] (0,3.449752)--(4,3.449752) node[right,black] {\(\Omega_0\)};
 \draw[black!45,densely dotted] (0,.104694)--(4,.104694) node[right,black] {\(\Omega_+\)};
 \draw[navy,line width=1.25pt] plot coordinates {(0.000,3.43648) (0.040,3.43521) (0.080,3.43381) (0.120,3.43227)
(0.160,3.43060) (0.200,3.42875) (0.240,3.42674) (0.280,3.42453)
(0.320,3.42211) (0.360,3.41946) (0.400,3.41655) (0.440,3.41338)
(0.480,3.40989) (0.520,3.40608) (0.560,3.40191) (0.600,3.39734)
(0.640,3.39234) (0.680,3.38687) (0.720,3.38089) (0.760,3.37435)
(0.800,3.36720) (0.840,3.35937) (0.880,3.35083) (0.920,3.34149)
(0.960,3.33130) (1.000,3.32017) (1.040,3.30802) (1.080,3.29478)
(1.120,3.28034) (1.160,3.26461) (1.200,3.24748) (1.240,3.22885)
(1.280,3.20858) (1.320,3.18657) (1.360,3.16267) (1.400,3.13675)
(1.440,3.10868) (1.480,3.07830) (1.520,3.04547) (1.560,3.01004)
(1.600,2.97185) (1.640,2.93077) (1.680,2.88664) (1.720,2.83935)
(1.760,2.78875) (1.800,2.73476) (1.840,2.67728) (1.880,2.61625)
(1.920,2.55164) (1.960,2.48347) (2.000,2.41178) (2.040,2.33666)
(2.080,2.25828) (2.120,2.17683) (2.160,2.09260) (2.200,2.00592)
(2.240,1.91718) (2.280,1.82686) (2.320,1.73548) (2.360,1.64359)
(2.400,1.55182) (2.440,1.46079) (2.480,1.37113) (2.520,1.28348)
(2.560,1.19842) (2.600,1.11648) (2.640,1.03814) (2.680,0.96378)
(2.720,0.89366) (2.760,0.82796) (2.800,0.76677) (2.840,0.71006)
(2.880,0.65772) (2.920,0.60960) (2.960,0.56546) (3.000,0.52507)
(3.040,0.48815) (3.080,0.45444) (3.120,0.42368) (3.160,0.39562)
(3.200,0.37002) (3.240,0.34668) (3.280,0.32539) (3.320,0.30597)
(3.360,0.28826) (3.400,0.27211) (3.440,0.25738) (3.480,0.24394)
(3.520,0.23169) (3.560,0.22052) (3.600,0.21032) (3.640,0.20103)
(3.680,0.19255) (3.720,0.18482) (3.760,0.17777) (3.800,0.17134)
(3.840,0.16548) (3.880,0.16013) (3.920,0.15525) (3.960,0.15080)
(4.000,0.14675)};
 \draw[rust,dashed,line width=1.15pt] plot coordinates {(0.000,3.43358) (0.040,3.43203) (0.080,3.43033) (0.120,3.42846)
(0.160,3.42642) (0.200,3.42418) (0.240,3.42173) (0.280,3.41904)
(0.320,3.41610) (0.360,3.41288) (0.400,3.40935) (0.440,3.40550)
(0.480,3.40127) (0.520,3.39665) (0.560,3.39159) (0.600,3.38606)
(0.640,3.38001) (0.680,3.37340) (0.720,3.36617) (0.760,3.35827)
(0.800,3.34964) (0.840,3.34022) (0.880,3.32994) (0.920,3.31872)
(0.960,3.30648) (1.000,3.29315) (1.040,3.27862) (1.080,3.26281)
(1.120,3.24560) (1.160,3.22689) (1.200,3.20657) (1.240,3.18452)
(1.280,3.16061) (1.320,3.13471) (1.360,3.10669) (1.400,3.07640)
(1.440,3.04373) (1.480,3.00852) (1.520,2.97063) (1.560,2.92994)
(1.600,2.88632) (1.640,2.83966) (1.680,2.78984) (1.720,2.73678)
(1.760,2.68042) (1.800,2.62070) (1.840,2.55762) (1.880,2.49120)
(1.920,2.42149) (1.960,2.34860) (2.000,2.27268) (2.040,2.19391)
(2.080,2.11256) (2.120,2.02891) (2.160,1.94332) (2.200,1.85620)
(2.240,1.76799) (2.280,1.67917) (2.320,1.59027) (2.360,1.50181)
(2.400,1.41435) (2.440,1.32842) (2.480,1.24455) (2.520,1.16323)
(2.560,1.08491) (2.600,1.00998) (2.640,0.93875) (2.680,0.87146)
(2.720,0.80829) (2.760,0.74929) (2.800,0.69449) (2.840,0.64380)
(2.880,0.59709) (2.920,0.55418) (2.960,0.51486) (3.000,0.47889)
(3.040,0.44602) (3.080,0.41601) (3.120,0.38863) (3.160,0.36365)
(3.200,0.34087) (3.240,0.32009) (3.280,0.30113) (3.320,0.28385)
(3.360,0.26809) (3.400,0.25371) (3.440,0.24060) (3.480,0.22864)
(3.520,0.21773) (3.560,0.20779) (3.600,0.19872) (3.640,0.19044)
(3.680,0.18290) (3.720,0.17602) (3.760,0.16974) (3.800,0.16402)
(3.840,0.15880) (3.880,0.15404) (3.920,0.14970) (3.960,0.14574)
(4.000,0.14212)};
 \draw[navy,line width=1.25pt] (2.72,2.95)--(3.02,2.95) node[right,black] {Stationary};
 \draw[rust,dashed,line width=1.15pt] (2.72,2.49)--(3.02,2.49) node[right,black] {Zero start};
 \node[above,anchor=south west] at (-.03,3.69) {Limiting scaled variance};
 \node[anchor=south west] at (-.03,-.83) {Contribution of the stationary start \((\times 10^{-4})\)};
 \begin{scope}[yshift=-2.16cm]
 \foreach \y/\lab in {0/0,.585/3,1.17/6}{
  \draw[black!12] (0,\y)--(4,\y);
  \node[left] at (0,\y) {\(\lab\)};
 }
 \draw[black!65] (0,1.32)--(0,0)--(4,0);
 \draw[deepteal,line width=1.2pt] plot coordinates {(0.000,0.02095) (0.040,0.02296) (0.080,0.02515) (0.120,0.02755)
(0.160,0.03018) (0.200,0.03305) (0.240,0.03620) (0.280,0.03964)
(0.320,0.04340) (0.360,0.04751) (0.400,0.05200) (0.440,0.05691)
(0.480,0.06227) (0.520,0.06812) (0.560,0.07450) (0.600,0.08146)
(0.640,0.08905) (0.680,0.09732) (0.720,0.10632) (0.760,0.11611)
(0.800,0.12676) (0.840,0.13832) (0.880,0.15087) (0.920,0.16448)
(0.960,0.17921) (1.000,0.19515) (1.040,0.21236) (1.080,0.23093)
(1.120,0.25092) (1.160,0.27241) (1.200,0.29546) (1.240,0.32014)
(1.280,0.34648) (1.320,0.37454) (1.360,0.40433) (1.400,0.43586)
(1.440,0.46910) (1.480,0.50401) (1.520,0.54050) (1.560,0.57845)
(1.600,0.61769) (1.640,0.65802) (1.680,0.69915) (1.720,0.74075)
(1.760,0.78245) (1.800,0.82376) (1.840,0.86419) (1.880,0.90314)
(1.920,0.93998) (1.960,0.97404) (2.000,1.00461) (2.040,1.03097)
(2.080,1.05243) (2.120,1.06833) (2.160,1.07811) (2.200,1.08127)
(2.240,1.07751) (2.280,1.06665) (2.320,1.04873) (2.360,1.02398)
(2.400,0.99285) (2.440,0.95598) (2.480,0.91419) (2.520,0.86844)
(2.560,0.81975) (2.600,0.76922) (2.640,0.71788) (2.680,0.66671)
(2.720,0.61657) (2.760,0.56816) (2.800,0.52202) (2.840,0.47852)
(2.880,0.43789) (2.920,0.40021) (2.960,0.36545) (3.000,0.33353)
(3.040,0.30430) (3.080,0.27758) (3.120,0.25318) (3.160,0.23091)
(3.200,0.21059) (3.240,0.19206) (3.280,0.17516) (3.320,0.15975)
(3.360,0.14570) (3.400,0.13288) (3.440,0.12118) (3.480,0.11052)
(3.520,0.10080) (3.560,0.09193) (3.600,0.08384) (3.640,0.07646)
(3.680,0.06973) (3.720,0.06360) (3.760,0.05800) (3.800,0.05290)
(3.840,0.04824) (3.880,0.04400) (3.920,0.04013) (3.960,0.03660)
(4.000,0.03338)};
 \end{scope}
 \node at (2,-3.03) {Scaled window length \(s=\lambda T\) (log scale)};
\end{tikzpicture}
\caption{The two limits in \eqref{eq:curves} (top) and their difference
\(\Phi_{\st}(s)-\Phi_{\ze}(s)\) (bottom).}
\label{fig:cross}
\end{figure}

The lower panel of Figure~\ref{fig:cross} shows how much the
stationary initial state contributes to the scaled variance.
Its contribution vanishes at both ends of the transition and is
largest when the window length is comparable to the relaxation time
of the controls.

The ordering \(\Omega_+<\Omega_0\) depends on the client Hessians
and the step size. Taking \(A_1=1,\ A_2=11/10\), and \(\gamma=9/10\)
with the remaining data unchanged gives
\(\Omega_+-\Omega_0=326320300/814507444443\approx 4.006\cdot10^{-4}>0\).
Appendix~\ref{app:cross} derives the two curves and verifies this reversal.

\section{The nonlinear correction, uniformly in the client count}\label{sec:nonlin}

With a common quadratic objective, the average of the client gradients
equals the gradient at the client mean. Consequently the clients can
move apart during a round without affecting the server trajectory.
For a nonlinear gradient, their dispersion can change the next server
iterate even if their mean stays fixed. We isolate this effect by
keeping a common objective and comparing gains
\(\alpha,\beta\in[\lambda_*,1]\), with \(\lambda_*>0\) fixed, as
\(\gamma\downarrow0\). The number of clients may grow.

\begin{assumption}[Common objective]\label{as:f}
All clients have the same fixed \(f\in C^5(\R^d)\), translated so that
\(g(0)=0\) for \(g=\nabla f\). For every \(y\),
\(\mu I\preceq Dg(y)\preceq LI\) with \(0<\mu\le L<\infty\).
The dimension \(d\) and local horizon \(H\) are fixed.
\end{assumption}

By Lemma~\ref{lem:box}, bounded innovations and strong convexity keep
the stationary iterates in a fixed ball for all \(N\) and small enough
\(\gamma\). It therefore suffices to control higher derivatives on
that ball. At the minimizer write
\[
 A=D^2 f(0),\qquad \cT=D^3 f(0),\qquad \cB=D^4 f(0).
\]
We contract indices from the right. For example,
\((\cT[v])_{ij}=\sum_k\cT_{ijk}v_k\),
\((\cT[C])_i=\sum_{jk}\cT_{ijk}C_{jk}\), and
\((\cB[C])_{ij}=\sum_{kl}\cB_{ijkl}C_{kl}\).
Thus \(\cB[y,C]=\cB[C]y\) and \(\cT[y,v]=\cT[v]y\).

Within a round, let \(Y_h=\avg{\theta_{c,h}}\) denote the client
mean after \(h\) local steps. Suppressing the round index, write
\(w_{c,h}=\theta_{c,h}-Y_h\) and
\(Q_h=\avg{w_{c,h}w_{c,h}^\top}\). In a Taylor expansion of the
average gradient about \(Y_h\), the linear term vanishes because
\(\avg{w_{c,h}}=0\). The first remaining correction is
\(D^2g(Y_h)[Q_h]/2\).

The gain changes \(Q_h\) through the variance of the controls.
We denote the leading variance factor of the linearized controls
by \(\kappa_\lambda\) and the resulting coefficient after averaging
the change in dispersion over the local steps by \(q_N\).
With \(\varepsilon_c\) distributed as an innovation of client \(c\),
define
\begin{equation}\label{eq:coeffa}
 \begin{aligned}
 \kappa_\lambda&=\frac{\lambda}{2-\lambda},&
 q_N&=\frac{(H-1)(2H-1)}{12H}(1-1/N)(\kappa_\alpha-\kappa_\beta),\\
 L_N&=\frac1{NH}A^{-1}CA^{-1},&
 v_N&=-q_N A^{-1}\cT[C],\\
 D_N&=q_N\cB[C]+\cT[v_N],&
 M_{3,N}&=\frac1N\sum_{c=1}^N\E\big[\varepsilon_c\cT[\varepsilon_c,\varepsilon_c]^\top\big].
 \end{aligned}
\end{equation}
Both gains give the same leading long-run covariance \(L_N\), but
the stationary means differ by \(\gamma^2v_N\) to leading order.
Evaluating the Hessian at the shifted mean contributes \(\cT[v_N]\)
to \(D_N\), alongside the direct fourth-derivative term \(q_N\cB[C]\).
The third moments of the innovations enter through the symmetric part
of \(M_{3,N}\). Together these terms give the coefficient in
\eqref{eq:headline},
\begin{equation}\label{eq:kn}
 \boxed{\displaystyle
 K_N=-A^{-1}D_NL_N-L_ND_N A^{-1}
     +\frac{q_N}{NH}A^{-1}(M_{3,N}+M_{3,N}^\top)A^{-1}.}
\end{equation}

\begin{theorem}[Uniform covariance difference]\label{thm:uniform}
Under Assumptions~\ref{as:noise} and~\ref{as:f}, fix \(\lambda_*>0\) and
take \(\alpha,\beta\in[\lambda_*,1]\). There are \(\gamma_0>0\) and
\(K<\infty\) such that, for \(0<\gamma\le\gamma_0\), each chain has a unique
invariant probability law on the zero-sum state space, with absolutely
summable server lag covariances. For stationary chains,
\begin{align}
 \norm{\Delta\Omega-\gamma^2K_N}&\le K\gamma^{5/2}/N,\qquad
       N\norm{K_N}\le K,\label{eq:u5}\\
 \norm{\Delta b-\gamma^2v_N}&\le K\gamma^{5/2},\label{eq:meanpaired}\\
 \sum_{k\in\Z}\norm{\Delta C(k)}&\le K\gamma^2/N,\qquad
 \sum_{k\in\Z}|k|\norm{\Delta C(k)}\le K\gamma/N.\label{eq:weighted}
\end{align}
The constants are independent of \(N\ge2\), the two gains in the indicated
interval, and the innovation laws subject to Assumption~\ref{as:noise}.
They may depend on \(d,H,\mu,L,\lambda_*,K_\varepsilon\) and derivative
bounds on a fixed ball for \(f\).
\end{theorem}

The normalized error \(\norm{N\gamma^{-2}\Delta\Omega-NK_N}\) in
\eqref{eq:u5} is at most \(K\sqrt\gamma\) for every sequence of client
counts. For a finite window, the weights in \eqref{eq:bartlett}
introduce a second error. The lag-weighted estimate in
\eqref{eq:weighted} bounds this error on the same scale.

\begin{corollary}[Stationary windows]\label{cor:long}
Under the hypotheses of Theorem~\ref{thm:uniform}, for every integer \(T\ge1\),
\begin{equation}\label{eq:u5w}
 \bignorm{\frac{NT}{\gamma^2}\Delta\Cov(\xa)-NK_N}
   \le K\left(\sqrt\gamma+\frac1{T\gamma}\right).
\end{equation}
Consequently
\begin{equation}\label{eq:msepaired}
 \Delta\MSE(T)=(b_\alpha+b_\beta)^\top\Delta b+
 \frac{\gamma^2}{NT}\left\{\tr(NK_N)+O\left(\sqrt\gamma+\frac1{T\gamma}\right)\right\}.
\end{equation}
\end{corollary}
\begin{proof}
Applying \eqref{eq:bartlett} to the lag differences and using
\eqref{eq:weighted}, we obtain
\[
 \norm{T\Delta\Cov(\xa)-\Delta\Omega}
 \le \frac1T\sum_k |k|\norm{\Delta C(k)}\le\frac{K\gamma}{NT}.
\]
The conclusions follow from \eqref{eq:u5} and \eqref{eq:mse}.
\end{proof}

As \(\gamma\downarrow0\) and \(T\gamma\to\infty\), both errors in
\eqref{eq:u5w} vanish. If \(N\norm{K_N}\) stays bounded away from zero,
\(\gamma^2K_N\) then gives the leading term of both
\(T\Delta\Cov(\xa)\) and \(\Delta\Omega\).

\subsection{Local dispersion, curvature, and noise asymmetry}

The structure of \(K_N\) reflects how the gain changes the dispersion
\(Q_h\). For the dynamics linearized at the optimum, denoted by a
superscript \(0\), Appendix~\ref{app:lrc} gives
\begin{equation}\label{eq:intuition}
 \E\Delta Q_h^0
   =\gamma^2\frac{h^2}{H}(1-1/N)(\kappa_\alpha-\kappa_\beta)C
       +O(\gamma^3).
\end{equation}
Two features of the control update explain the factors in
\eqref{eq:intuition}. Across rounds, the squared weights of the
limiting control filter sum to
\(\lambda^2\sum_{j\ge0}(1-\lambda)^{2j}=\kappa_\lambda\).
Within a round, the same correction enters each of the first \(h\)
steps, so its contribution to the dispersion is proportional to
\(h^2\). The factor \((H-1)(2H-1)/(12H)\) in \(q_N\) is the average
of \(h^2/(2H)\) over \(h=0,\ldots,H-1\).

The dispersion term \(D^2g(Y_h)[Q_h]/2\) changes the linear response
in two ways. Variation of \(D^2g(Y_h)\) with \(Y_h\) contributes
\(q_N\cB[C]\), while the shift \(\gamma^2v_N\) of the mean changes
the Hessian by \(\gamma^2\cT[v_N]\) to leading order. Their combined
effect on the covariance is the derivative of \(L_N\) with respect
to \(A\) in direction \(D_N\),
\[
 \left.\frac{d}{ds}\left\{(A+sD_N)^{-1}\frac{C}{NH}
                   (A+sD_N)^{-1}\right\}\right|_{s=0}
   =-A^{-1}D_NL_N-L_ND_N A^{-1}.
\]
This derivative accounts for the first two terms in \eqref{eq:kn}.
The last term comes from a dependence that persists despite linear
orthogonality. Equal innovation covariances make the linear server
iterate uncorrelated with each linear disagreement at every lag.
The server can still be correlated with the \emph{square} of a
disagreement, since the same innovation can occur in all three
factors. Its third moment produces \(M_{3,N}\).

Central symmetry of the innovations eliminates this third moment.
If the objective is also even, the stationary bias vanishes at both
gains, isolating the effect of the fourth derivative.

\begin{theorem}[Sharper fixed-client error under symmetry]\label{thm:even}
In addition to the conditions of Theorem~\ref{thm:uniform}, suppose \(f\)
is even and \(C^6\), every innovation law is centrally symmetric, and
\(N,\alpha,\beta\) are fixed. Then \(b_\alpha=b_\beta=0\),
\(D_N=q_N\cB[C]\), \(M_{3,N}=0\), and, for \(\lgam=1+\log(1/\gamma)\),
\begin{equation}\label{eq:even}
 \Delta\Omega=\gamma^2K_N+O(\gamma^3\lgam),\qquad
 \frac{T}{\gamma^2}\Delta\Cov(\xa)
   =K_N+O\left(\gamma\lgam+\frac1{T\gamma}\right).
\end{equation}
\end{theorem}
The constant in \eqref{eq:even} can depend on \(N\).
Appendix~\ref{app:even} obtains the sharper power of \(\gamma\) by
using symmetry before summing the lag covariances.

\subsection{Cancellation of the second-order coefficient}

The curvature and noise contributions can also cancel each other.
Multiplying \eqref{eq:kn} on both sides by \(A\) gives the criterion
\begin{equation}\label{eq:zero}
 K_N=0\quad\Longleftrightarrow\quad
 D_NA^{-1}C+CA^{-1}D_N=q_N(M_{3,N}+M_{3,N}^\top).
\end{equation}
When the right-hand side vanishes, set
\(U=A^{-1/2}D_NA^{-1/2}\) and \(V=A^{-1/2}CA^{-1/2}\).
Then \eqref{eq:zero} reduces to \(UV+VU=0\), or
\((v_i+v_j)U_{ij}=0\) in an eigenbasis of \(V\) with eigenvalues
\(v_i\). Since \(V\succeq0\), only entries of \(U\) on
\(\ker V\times\ker V\) can survive. Thus, when the right-hand side
of \eqref{eq:zero} vanishes and \(C\succ0\), cancellation is equivalent
to \(D_N=0\).

In one dimension the contributions can be compared directly.
Writing \(A=a,\ C=\sigma^2,\ t_j=f^{(j)}(0)\), and
\(\bar m_3=\avg{\E\varepsilon_c^3}\), we obtain
\begin{equation}\label{eq:scalar}
 NK_N=-\frac{2q_N\sigma^4}{Ha^3}
           \left(t_4-\frac{t_3^2}{a}\right)
          +\frac{2q_N}{Ha^2}t_3\bar m_3 .
\end{equation}
With symmetric noise, the balance is between \(t_4\) and \(t_3^2/a\).
For example, take \(N=H=2,\ \alpha=1/2,\ \beta=1\) and symmetric
innovations of unit variance, so \(q_N=-1/24\). If the gradient is
\(ay+\delta y^3/6\) near zero, with a smooth even cutoff on the quartic
part of \(f\) as in Section~\ref{sec:witness}, then \(t_3=0\) and \(t_4=\delta\). Both stationary
means vanish, yet \(\Delta\Omega=\delta\gamma^2/(48a^3)+O(\gamma^3\lgam)\).
Thus a variance difference can persist in the absence of any bias.

\subsection{Examples that separate the mechanisms}\label{sec:witness}

The scalar formula suggests varying the derivatives of the objective
and the third moments of the noise separately. In each example we
compare distinct gains and add a polynomial perturbation to
\(y^\top Ay/2\). Multiplying the polynomial by a smooth, even, compactly
supported function \(\chi\) equal to one near zero preserves the desired
derivatives at the optimum. The resulting perturbation has bounded
Hessian, so any sufficiently small fixed amplitude preserves
Assumption~\ref{as:f}.

\begin{example}[The mean feeds back into covariance]\label{ex:feedback}
Let \(A=aI,\ C=I\), take a unit vector \(u\), and add
\(\chi(y)\delta(u^\top y)^3/6\). For independent Rademacher coordinates,
\(\cB=0,\ \cT=\delta u^{\otimes3}\), and
\[
 v_N=-q_N\delta u/a,\quad D_N=-q_N\delta^2uu^\top/a,\quad
 K_N=\frac{2q_N\delta^2}{NHa^4}uu^\top .
\]
Here the entire difference comes from the shift of the mean.
Although \(\cB=0\), the matrix \(\cT[v_N]\) is nonzero.
\end{example}

\begin{example}[Directional effects of opposite signs]\label{ex:indef}
To isolate the fourth derivative, take \(A=I,\ C=\diag(1,4)\),
and \(u=(1,1)^\top\), and add \(\chi(y)\delta(u^\top y)^4/24\) with
\(\delta>0\). For independent random signs scaled by \(1\) and \(2\),
the mean shift vanishes and \(\cB[C]\) is positive semidefinite.
The covariance correction \(K_N\), however, is a nonzero multiple of
\[
 uu^\top C+Cuu^\top=\begin{pmatrix}2&5\\5&8\end{pmatrix},
 \qquad \det(uu^\top C+Cuu^\top)=-9.
\]
The negative determinant gives opposite signs in the two eigenvector
directions for all sufficiently small steps. The ordering of the
control variances therefore induces no Loewner ordering of the
long-run server covariances.
\end{example}

\begin{example}[Reflected noise with the same covariance]\label{ex:skew}
Set \(A=\diag(1,2),\ C=I,\ u=(1,1)^\top/\sqrt2,\ \mathbf{e}_1=(1,0)^\top\). Add
\[
 \chi(y)\left\{\frac{\delta}{6}(u^\top y)^3+
       \frac{\delta^2(u^\top A^{-1}u)}{24}(u^\top y)^4\right\}.
\]
The cubic and quartic terms have been chosen so that the two
contributions to \(D_N\) cancel. We can now change the remaining term
in \eqref{eq:kn} by reflecting the noise. Let \(Z\) take the value
\(\sqrt2\) with probability \(1/3\) and \(-1/\sqrt2\) otherwise,
and let \(V\) be an independent Rademacher variable. Compare the two
innovation laws \((Z,V)^\top\) and \((-Z,V)^\top\), each common to all
clients. Since \(\E Z=0,\ \E Z^2=1\), and \(\E Z^3=1/\sqrt2\),
the reflection preserves \(C\) and \(v_N\), while
\[
 M_{3,N}^{\pm}=\pm\frac{\delta}{2\sqrt2}\mathbf{e}_1u^\top,\qquad
 \mathbf{e}_1^\top(NK_N^\pm)\mathbf{e}_1=\pm\frac{q_N\delta}{2H}.
\]
For fixed distinct gains, \(\inf_{N\ge2}|q_N|>0\). The uniform
remainder in \eqref{eq:u5} therefore ensures opposite signs for the
two directional covariance differences at a single sufficiently small
step size, simultaneously for all \(N\ge2\).
\end{example}
\subsection{Proof strategy for the uniform expansion}\label{sec:overview}

The last example illustrates why the proof must retain the factor
\(1/N\) in the error. We first separate the part of the server trajectory
that is identical at both gains. By the common-Hessian cancellation in
Section~\ref{sec:quad}, linearizing at zero with the same innovations
gives a single reference process \(X_t\). Write \(P=I-\gamma A\),
\(R=P^H\), \(M=I-R\), and \(m(y)=g(y)-Ay\). The nonlinear contribution
to a round is determined by
\[
 F_t^\lambda=\sum_{h=0}^{H-1}P^{H-1-h}\avg{m(\theta_{c,t,h}^\lambda)}.
\]
Both server equations have the same innovation \(\eta_t\), so
\[
 x_{t+1}^\lambda=Rx_t^\lambda+\eta_t-\gamma F_t^\lambda,
 \qquad X_{t+1}=RX_t+\eta_t .
\]
Subtracting these recursions expresses \(x^\lambda-X\) as a linear
filter of \(F^\lambda\). A shift in either argument leaves the bilateral
sum \(\calS\) unchanged, so the filter enters this sum only through
its total weight \(-\mathcal H_\gamma=-\gamma M^{-1}\).
Expanding the two covariances and subtracting yields
\begin{equation}\label{eq:master}
 \begin{aligned}
 \Delta\Omega={}&-\calS(X,\Delta F)\mathcal H_\gamma^\top
                   -\mathcal H_\gamma\calS(X,\Delta F)^\top+\mathcal H_\gamma J_F \mathcal H_\gamma^\top,\\
 J_F={}&\calS(F^\beta,\Delta F)+\calS(\Delta F,F^\beta)
                         +\calS(\Delta F,\Delta F).
 \end{aligned}
\end{equation}
Since \(\mathcal H_\gamma=A^{-1}/H+O(\gamma)\) is bounded, we need
the coefficient of \(\calS(X,\Delta F)\) to within
\(O(\gamma^{5/2}/N)\) and a bound of this order on \(J_F\).

\paragraph{Where the factor \(1/N\) comes from.}
Replacing one innovation in one client changes the server model by
\(O(\gamma/N)\) in the first round. This change can persist for order
\(1/\gamma\) rounds, giving a total response of order at most \(1/N\).
The same replacement has a much larger immediate effect on the
client's control, but the direct response decays geometrically.
When we compare two gains, the linear disagreement cancels from the
average gradient. As a result the time sum of the response bounds
for \(x^\alpha-x^\beta\) is only \(O(\gamma^2/N)\).

The covariance estimate multiplies two such response bounds for the
same innovation. Each supplies a factor \(1/N\), and summing over
the \(NH\) independent inputs in a round leaves one factor \(1/N\).
Appendix~\ref{app:basic} establishes the pathwise estimates used in
this argument. Appendix~\ref{app:influence} performs the summation,
including the lag weight needed for \eqref{eq:weighted}.

\paragraph{Which terms contribute to \(K_N\).}
Expanding the gradient at the local mean gives
\(\Delta F=G+J+\cR\), where \(G\) is quadratic in the linearized
disagreements and \(J\) contains the curvature and mean-shift terms.
Lemma~\ref{lem:seven} bounds the response of each Taylor remainder to
one input. The preceding summation then puts both
\(\calS(X,\cR)\) and \(J_F\) within the required error.

The two remaining cross-covariances involve different moments.
In \(\calS(X,G)\) all three linear factors must share one innovation
to have nonzero expectation, giving \(M_{3,N}\). The mixed curvature
term in \(\calS(X,J)\) involves four factors. Orthogonality eliminates
two of the three covariance pairings, leaving the one that pairs the
server with the local mean. The fourth cumulant contributes at a
smaller order. Combining the surviving pairing with the mean shift
gives the \(D_N\) terms of \eqref{eq:kn}, as shown in
Appendix~\ref{app:lrc}.

\clearpage
\section{Averaging windows, stationary bias, and mean-square error}\label{sec:window}

Corollary~\ref{cor:long} gives the covariance difference between two
gains. Comparing mean-square errors also requires the two biases.
As the window grows, fluctuations around each stationary mean diminish,
whereas the distance from that mean to the minimizer stays fixed. We first determine the scales of these two
contributions to \eqref{eq:mse} at a given gain and then compare the
errors at different gains.

In addition to Assumptions~\ref{as:noise} and~\ref{as:f}, suppose
that the derivatives of \(f\) of orders three through five are bounded
on \(\R^d\). Unless otherwise specified, the label \(\lambda\) denotes
a gain in \([\lambda_*,1]\) or the FedAvg recursion \(\FA\), for which
we set \(\kappa_{\FA}=0\). Comparisons using Corollary~\ref{cor:long}
are between two positive gains.

\subsection{The leading covariance for every window length}

At a fixed positive gain the server retains the effect of a gradient
innovation for order \(1/\gamma\) rounds. A much shorter window has
nearly the covariance of one stationary iterate, governed by the
solution \(S_C\) of \(AS_C+S_CA=C\). A much longer window has leading
covariance \(L_N/T\). The transition depends on the window length
in units of the server relaxation time. Write
\[
 \tau=T\gamma,\qquad u=\sqrt{\gamma/N}+\gamma,\qquad
 v=\frac{\gamma}{N(1+\tau)},\qquad L_*=\frac1H A^{-1}CA^{-1}.
\]
The factor \(v\) interpolates between the variance scales
\(\gamma/N\) and \(1/(NT)\), while \(u\) controls the error relative
to this scale. The matrix multiplying \(v\) comes from the triangular
weights in \eqref{eq:bartlett}. With
\(S_C=\int_0^\infty e^{-As}Ce^{-As}\dif s\), define, for \(0<\tau<\infty\),
\begin{equation}\label{eq:phi}
 \begin{aligned}
 \Sigma_0(\tau)&=\int_0^\tau(1-r/\tau)
          \{S_Ce^{-HAr}+e^{-HAr}S_C\}\dif r,\\
 \Sigma(\tau)&=\frac{1+\tau}{\tau}\Sigma_0(\tau).
 \end{aligned}
\end{equation}
The two products in the integrand account for opposite lags and may
differ when \(A\) and \(C\) do not commute. By continuity,
\(\Sigma_0(0)=0,\ \Sigma(0)=S_C\), and
\(\Sigma_0(\infty)=\Sigma(\infty)=L_*\).

\begin{theorem}[Leading covariance and centered Gaussian limit]\label{thm:windows}
Uniformly over the indicated labels and \(N\ge2,\ T\ge1\), for sufficiently
small \(\gamma\),
\begin{equation}\label{eq:leading}
 \norm{\Cov(\xa^\lambda)-v\Sigma(\tau)}\le Kuv,\qquad
 \norm{N\Omega_\lambda-L_*}\le Ku .
\end{equation}
For any sequence of admissible labels and client counts with
\(\gamma\downarrow0\) and \(T\gamma\to\tau_0\in[0,\infty]\),
\begin{equation}\label{eq:clt}
 \frac{\xa^\lambda-b_\lambda}{\sqrt v}
     \ \Longrightarrow\ \mathcal N_d(0,\Sigma(\tau_0)),
\end{equation}
where the limiting covariance \(\Sigma(\tau_0)\) may be singular.
\end{theorem}

The limiting matrix in \eqref{eq:clt} depends on \(T\gamma\) but is
common to every admissible gain. Thus the leading approximation in
\eqref{eq:leading} gives the variance scale for the MSE, while
\eqref{eq:u5w} distinguishes gains on a finer scale for long windows.

In one dimension,
\(\Sigma_0(\tau)=\sigma^2[1-g_0(Ha\tau)]/(Ha^2)\).
The function \(g_0\) also appears in Theorem~\ref{thm:cross}, where
the window spans the relaxation time of the controls. Here it spans
the relaxation time of the server. Appendix~\ref{app:windows} derives
both limits in this subsection from the linear reference process.

\subsection{Individual and matched stationary bias}\label{sec:means}

The same server fluctuations that determine \(S_C\) also contribute
a term of order \(\gamma/N\) to the bias. By contrast, dispersion
among clients within a round gives a term of order \(\gamma^2\)
that can persist as \(N\) grows. Following Tang and Peng~\cite{tp},
we separate the effects of local steps and persistent controls in
this second term by writing
\begin{equation}\label{eq:bs}
 \begin{aligned}
 B_{11}&=-\tfrac12 A^{-1}\cT[S_C],&
 B_{\rm loc}&=-\tfrac{H-1}4 A^{-1}\cT[C],\\
 B_{\rm ctrl}&=-\tfrac{(H-1)(2H-1)}{12H}A^{-1}\cT[C],&
 B_\lambda&=B_{\rm loc}+\kappa_\lambda B_{\rm ctrl}.
 \end{aligned}
\end{equation}

\begin{proposition}[Mean expansions]\label{prop:means}
Uniformly over \(N\ge2\) and
\(\lambda,\alpha,\beta\in(0,1]\cup\{\FA\}\), the stationary means satisfy
\begin{align}
 b_\lambda&=\frac{\gamma}N B_{11}+\gamma^2B_\lambda+
                      O(\gamma^2/N+\gamma^3),\label{eq:individual}\\
 b_\alpha-b_\beta
 &=\gamma^2(1-1/N)(\kappa_\alpha-\kappa_\beta)B_{\rm ctrl}
       +O\big(\gamma^2\sqrt{\gamma/N}+\gamma^3\big).\label{eq:refmean}
\end{align}
\end{proposition}
Only \(B_{\rm ctrl}\) carries the gain dependence in the individual
expansion \eqref{eq:individual}. Subtracting two such expansions would
miss the factor \(1-1/N\) in \eqref{eq:refmean}, since the resulting
discrepancy is of the same order as the \(O(\gamma^2/N)\) part of the
remainder. Appendix~\ref{app:bias} obtains the sharper comparison by
canceling the common term before approximating the two means.

The same mean shift enters the covariance through \(\cT[v_N]\).
The scalar gradient \(g(y)=y+\tfrac12\log\cosh y\) isolates this
feedback term when the noise is symmetric. Take unit noise variance,
\(N=H=2\), and \((\alpha,\beta)=(1/2,1)\).
Since \(g'(0)=1,\ g''(0)=1/2\), and \(g'''(0)=0\), the fourth-derivative
and skewness terms in \eqref{eq:scalar} vanish. Substituting these
values into \eqref{eq:refmean} and \eqref{eq:scalar} gives
\begin{equation}\label{eq:logcosh}
 \Delta b=\gamma^2/48+O(\gamma^{5/2}),\qquad
 \Delta\Omega=-\gamma^2/192+O(\gamma^{5/2}).
\end{equation}

\paragraph{Affine client offsets.}
The preceding comparison also identifies which kind of client
heterogeneity can be removed by a change of variables. Let
\(g_c(y)=g(y)+a_c\) with uniformly bounded offsets and \(\avg{a_c}=0\).
For positive gain the translated controls
\(\tilde\xi_c=\xi_c+a_c\) satisfy the common-objective recursion,
so the stationary server process is unchanged. In FedAvg the same
translation leaves fixed corrections \(a_c\), which contribute to
the dispersion even in stationarity.

For scalar gradients, write \(a=g'(0),\ t_3=g''(0)\),
\(\Sigma_a=\avg{a_c^2}\), and \(C=\sigma^2\). For
\(\alpha\in\{1/2,1\}\), Appendix~\ref{app:bias} gives
\begin{equation}\label{eq:aff}
 \frac{b_\alpha^{\rm aff}-b_{\FA}^{\rm aff}}{\gamma^2}
 =\frac{(H-1)(2H-1)t_3}{12a}
       \left[\Sigma_a-\frac{\kappa_\alpha}H(1-1/N)\sigma^2\right]
       +O(\sqrt{\gamma/N}+\gamma).
\end{equation}
The bracket compares the fixed dispersion \(\Sigma_a\) in FedAvg
with the dispersion induced by control noise. Appendix~\ref{app:tracking}
describes how the latter builds up from zero initial controls.

\subsection{Bias and variance on comparable scales}

The two terms of \eqref{eq:individual} have scales \(\gamma/N\)
and \(\gamma^2\), whose relative size is determined by \(N\gamma\).
Write \(h_b\) for the larger scale up to a constant and \(B_*\) for
the limit of \(b_\lambda/h_b\). Comparing \(h_b^2\) with the variance
scale \(v\) gives the ratio \(a_b=h_b^2/v\) in Table~\ref{tab:scale}.
When \(B_*\ne0\), a finite positive limit of \(a_b\) puts the squared
bias and the variance on the same scale whenever the limiting
covariance is nonzero.

\begin{corollary}[Joint error scales]\label{cor:scales}
Let \(s_b=\gamma/N+\gamma^2\). Under the conditions of
Theorem~\ref{thm:windows} the stationary mean-square error satisfies
\begin{equation}\label{eq:raw}
 \MSE_\lambda(T)=\bignorm{\frac{\gamma}N B_{11}+\gamma^2B_\lambda}^2
       +v\tr\Sigma(T\gamma)+O(\gamma s_b^2+uv).
\end{equation}
For a fixed label and \(T\gamma\to\tau_0\), choose \(h_b,B_*,a_b\) as in
Table~\ref{tab:scale}. If \(a_b\to a_0\in(0,\infty)\), then
\begin{equation}\label{eq:critical}
 \frac{\xa^\lambda}{h_b}\Longrightarrow
       \mathcal N_d(B_*,\Sigma(\tau_0)/a_0),\qquad
 \frac{\MSE_\lambda(T)}{h_b^2}\longrightarrow
       \norm{B_*}^2+\frac{\tr\Sigma(\tau_0)}{a_0}.
\end{equation}
If \(a_b\to\infty\), then \(\xa^\lambda/h_b\to B_*\) in \(L^2\),
whereas \(a_b\to0\) gives
\(\MSE_\lambda(T)/v\to\tr\Sigma(\tau_0)\).
\end{corollary}
\begin{table}[t]
\centering
\caption{Bias scale, limiting coefficient, and ratio to the variance
scale in Corollary~\ref{cor:scales}. In the middle regime both terms
contribute to \(B_*\) and can cancel.}
\label{tab:scale}
\vspace{.45em}
\renewcommand{\arraystretch}{1.32}
\begin{tabular}{@{}llll@{}}
\toprule
Client regime & \(h_b\) & \(B_*\) & \(a_b\)\\
\midrule
\(N\gamma\to0\)&\(\gamma/N\)&\(B_{11}\)&\(\gamma(1+T\gamma)/N\)\\
\(N\gamma\to p\in(0,\infty)\)&\(\gamma^2\)&\(B_{11}/p+B_\lambda\)&\(N\gamma^3(1+T\gamma)\)\\
\(N\gamma\to\infty\)&\(\gamma^2\)&\(B_\lambda\)&\(N\gamma^3(1+T\gamma)\)\\
\bottomrule
\end{tabular}
\end{table}
\begin{proof}
Since the remainder in \eqref{eq:individual} is \(O(\gamma s_b)\),
squaring the mean and substituting \eqref{eq:leading} into
\eqref{eq:mse} gives \eqref{eq:raw}. In each row of
Table~\ref{tab:scale}, \(s_b=O(h_b)\) and \(b_\lambda/h_b\to B_*\),
so the distributional and moment limits follow from \eqref{eq:clt}
and \eqref{eq:raw}, respectively. In particular, when \(a_b\to\infty\)
the centered second moment divided by \(h_b^2\) tends to zero.
\end{proof}

\paragraph{Comparing gains.}
The leading variance in \eqref{eq:raw} is common to both gains,
so a direct comparison requires the finer expansion \eqref{eq:msepaired}.
For fixed \(N\) and two fixed positive gains, the common first-order
bias is of size \(O(\gamma/N)\), while the difference of the biases
is \(O(\gamma^2)\). Their product suggests scaling by \(N/\gamma^3\).
After this rescaling, the covariance contribution is \(O(1/(T\gamma))\)
as \(T\gamma\to\infty\), leaving
\begin{equation}\label{eq:fixed}
 \frac{N}{\gamma^3}\Delta\MSE(T)\longrightarrow 2 B_{11}^\top v_N.
\end{equation}
In the log-cosh example \eqref{eq:logcosh}, \(B_{11}=-1/8\). The
positive shift in the mean moves it closer to zero, giving
\(\Delta\MSE(T)=-\gamma^3/384+o(\gamma^3)\).

As \(N\) increases, the second bias term can be as large as the first
or larger. Retaining both in the sum of means in \eqref{eq:msepaired}
gives the uniform expansion
\begin{equation}\label{eq:bridge}
\begin{aligned}
 \Delta\MSE(T)={}&
  \left(\frac{2\gamma}N B_{11}+\gamma^2(B_\alpha+B_\beta)\right)^\top
                    \gamma^2v_N+\frac{\gamma^2}{NT}\tr(NK_N)\\
 &+O\left(s_b\gamma^{5/2}+\gamma^3s_b+
       \frac{\gamma^2}{NT}\left(\sqrt\gamma+\frac1{T\gamma}\right)\right).
\end{aligned}
\end{equation}
The first two remainder terms come from approximating the difference
and the sum of the means, respectively. The last is the window error.

In the regime \(N\gamma\to\infty\), the client-independent bias
coefficient determines the comparison provided \(u/a_b\to0\).
This condition makes the variance error \(O(uv)\) in \eqref{eq:raw}
negligible on the \(\gamma^4\) scale, so subtracting at two fixed
labels gives
\[
 \gamma^{-4}\Delta\MSE(T)\ \longrightarrow\
        \norm{B_\alpha}^2-\norm{B_\beta}^2 .
\]
For \(\kappa_\alpha>\kappa_\beta\) and \(\cT[C]\ne0\), the limit is
positive because the two coefficients in \eqref{eq:bs} multiplying
\(A^{-1}\cT[C]\) have the same sign. When \(N\gamma\to p\in(0,\infty)\),
the cross term with \(B_{11}/p\) can change the ordering. An explicit
cancellation is given in Appendix~\ref{app:onebias}.

\paragraph{The effect of retuning the step size.}
Return to the log-cosh gradient, now with \(H=2\) and growing
\(N\). Take \(N\gamma\to1\) and \(NT\gamma^4\to s\in(0,\infty)\).
In this regime both bias terms contribute, and \(T\gamma\to\infty\)
makes the limiting variance of the average on the \(\gamma^{-4}\)
scale equal to \(1/(2s)\) at either gain. Since \(B_{11}=-1/8\),
\(B_{1/2}=-7/48\), and \(B_1=-3/16\), the scaled MSE limits in
\eqref{eq:critical} for gains \(1/2\) and \(1\), respectively, are
\[
 (13/48)^2+1/(2s)\qquad\text{and}\qquad (5/16)^2+1/(2s).
\]
At \(s=1\) these equal \(1321/2304\approx0.5734\) and
\(153/256\approx0.5977\). Halving the gain therefore reduces the
limiting error by about \(4.07\%\) at a common step size.

Since the limiting variance is the same at both gains, the entire
improvement comes from the reduction in squared bias. Now keep
\(N\), \(H\), and \(T\) unchanged and use the smaller step size
\(\tilde\gamma=\gamma^{3/2}\) at unit gain. The bias is then
\(O(\gamma^{5/2}+\gamma^3)=o(\gamma^2)\), yet the window is still
long enough for the same variance limit because
\(T\tilde\gamma\to\infty\). The scaled MSE therefore tends to
\(1/(2s)\), a reduction of \(16.34\%\) at \(s=1\) from the original
unit-gain value.

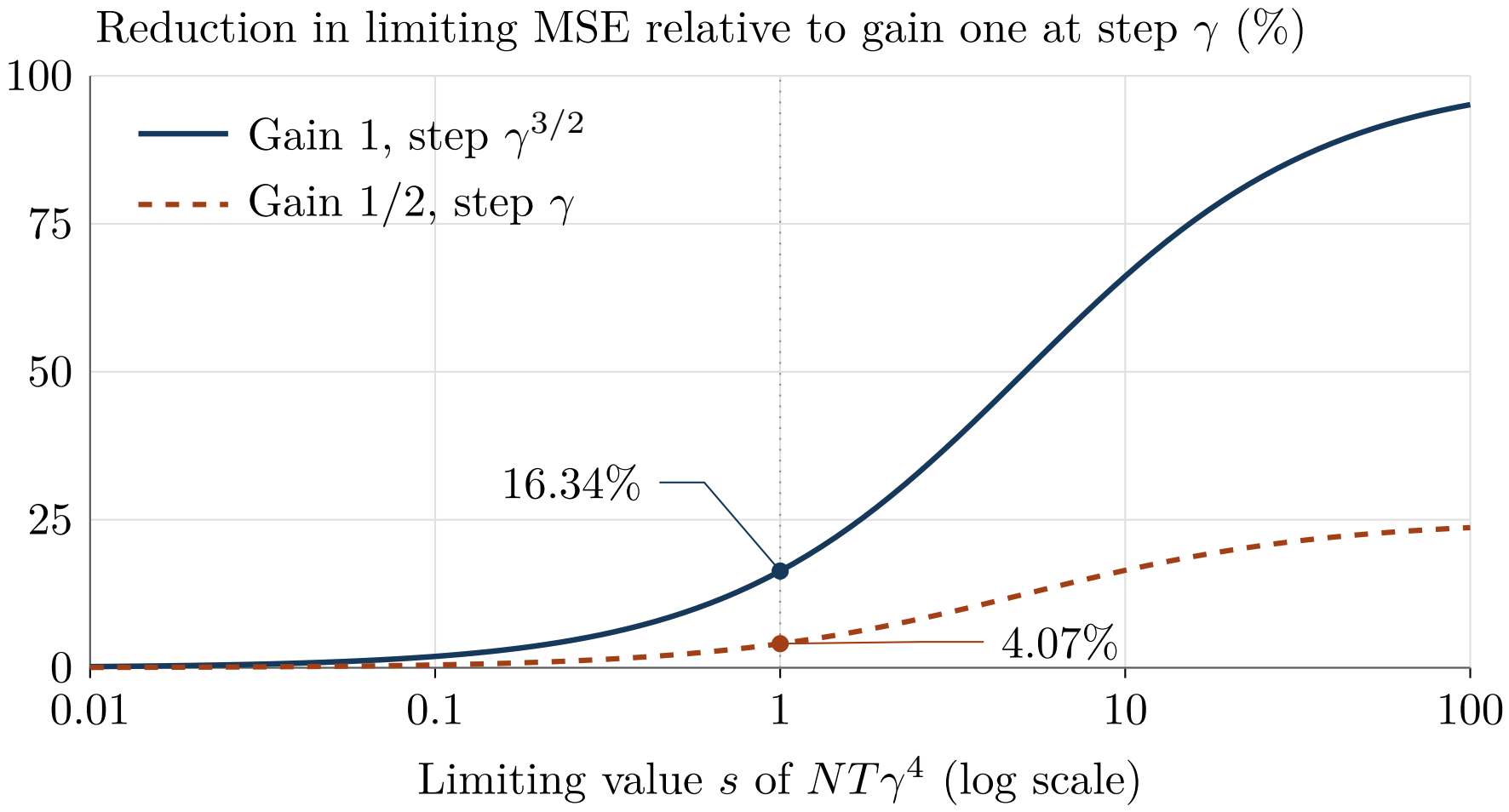
\begin{figure}[!ht]
\centering
\begin{tikzpicture}[x=2.68cm,y=1cm,font=\small]
 \foreach \x/\lab in {0/{0.01},1/{0.1},2/1,3/10,4/100}{
   \draw[black!12] (\x,0)--(\x,4.60);
   \draw (\x,0)--+(0,-.08) node[below] {\(\lab\)};
 }
 \foreach \y/\lab in {0/0,1.15/25,2.30/50,3.45/75,4.60/100}{
   \draw[black!12] (0,\y)--(4,\y);
   \node[left] at (0,\y) {\(\lab\)};
 }
 \draw[black!65] (0,4.60)--(0,0)--(4,0);
 \node[anchor=south west] at (-.035,4.64) {Reduction in limiting MSE relative to gain one at step \(\gamma\) (\%)};
 \draw[black!45,dotted] (2,0)--(2,4.6);
 \draw[navy,line width=1.22pt] plot coordinates {(0.000,0.008967) (0.040,0.009830) (0.080,0.010776) (0.120,0.011813)
(0.160,0.012950) (0.200,0.014195) (0.240,0.015560) (0.280,0.017056)
(0.320,0.018695) (0.360,0.020490) (0.400,0.022458) (0.440,0.024613)
(0.480,0.026973) (0.520,0.029559) (0.560,0.032391) (0.600,0.035491)
(0.640,0.038887) (0.680,0.042604) (0.720,0.046672) (0.760,0.051125)
(0.800,0.055997) (0.840,0.061328) (0.880,0.067158) (0.920,0.073534)
(0.960,0.080504) (1.000,0.088123) (1.040,0.096446) (1.080,0.105538)
(1.120,0.115464) (1.160,0.126298) (1.200,0.138117) (1.240,0.151005)
(1.280,0.165051) (1.320,0.180351) (1.360,0.197005) (1.400,0.215123)
(1.440,0.234819) (1.480,0.256212) (1.520,0.279429) (1.560,0.304602)
(1.600,0.331870) (1.640,0.361373) (1.680,0.393257) (1.720,0.427670)
(1.760,0.464762) (1.800,0.504682) (1.840,0.547577) (1.880,0.593589)
(1.920,0.642854) (1.960,0.695498) (2.000,0.751634) (2.040,0.811360)
(2.080,0.874752) (2.120,0.941867) (2.160,1.012731) (2.200,1.087342)
(2.240,1.165663) (2.280,1.247622) (2.320,1.333107) (2.360,1.421965)
(2.400,1.514000) (2.440,1.608977) (2.480,1.706617) (2.520,1.806603)
(2.560,1.908583) (2.600,2.012173) (2.640,2.116963) (2.680,2.222523)
(2.720,2.328411) (2.760,2.434179) (2.800,2.539381) (2.840,2.643579)
(2.880,2.746355) (2.920,2.847311) (2.960,2.946080) (3.000,3.042328)
(3.040,3.135759) (3.080,3.226116) (3.120,3.313186) (3.160,3.396796)
(3.200,3.476815) (3.240,3.553152) (3.280,3.625755) (3.320,3.694605)
(3.360,3.759718) (3.400,3.821135) (3.440,3.878924) (3.480,3.933173)
(3.520,3.983989) (3.560,4.031493) (3.600,4.075815) (3.640,4.117096)
(3.680,4.155480) (3.720,4.191116) (3.760,4.224154) (3.800,4.254742)
(3.840,4.283028) (3.880,4.309155) (3.920,4.333262) (3.960,4.355484)
(4.000,4.375951)};
 \draw[rust,dashed,line width=1.17pt] plot coordinates {(0.000,0.002232) (0.040,0.002447) (0.080,0.002682) (0.120,0.002940)
(0.160,0.003223) (0.200,0.003533) (0.240,0.003873) (0.280,0.004245)
(0.320,0.004653) (0.360,0.005100) (0.400,0.005589) (0.440,0.006126)
(0.480,0.006713) (0.520,0.007357) (0.560,0.008062) (0.600,0.008833)
(0.640,0.009678) (0.680,0.010604) (0.720,0.011616) (0.760,0.012724)
(0.800,0.013937) (0.840,0.015264) (0.880,0.016715) (0.920,0.018302)
(0.960,0.020037) (1.000,0.021933) (1.040,0.024004) (1.080,0.026267)
(1.120,0.028738) (1.160,0.031434) (1.200,0.034376) (1.240,0.037584)
(1.280,0.041079) (1.320,0.044887) (1.360,0.049032) (1.400,0.053542)
(1.440,0.058444) (1.480,0.063768) (1.520,0.069547) (1.560,0.075812)
(1.600,0.082599) (1.640,0.089942) (1.680,0.097877) (1.720,0.106442)
(1.760,0.115674) (1.800,0.125610) (1.840,0.136286) (1.880,0.147738)
(1.920,0.159999) (1.960,0.173102) (2.000,0.187073) (2.040,0.201938)
(2.080,0.217716) (2.120,0.234420) (2.160,0.252057) (2.200,0.270627)
(2.240,0.290121) (2.280,0.310519) (2.320,0.331795) (2.360,0.353911)
(2.400,0.376818) (2.440,0.400456) (2.480,0.424758) (2.520,0.449643)
(2.560,0.475025) (2.600,0.500807) (2.640,0.526889) (2.680,0.553161)
(2.720,0.579516) (2.760,0.605840) (2.800,0.632024) (2.840,0.657957)
(2.880,0.683537) (2.920,0.708664) (2.960,0.733247) (3.000,0.757202)
(3.040,0.780456) (3.080,0.802944) (3.120,0.824615) (3.160,0.845425)
(3.200,0.865341) (3.240,0.884340) (3.280,0.902410) (3.320,0.919546)
(3.360,0.935752) (3.400,0.951038) (3.440,0.965421) (3.480,0.978923)
(3.520,0.991571) (3.560,1.003394) (3.600,1.014425) (3.640,1.024699)
(3.680,1.034253) (3.720,1.043122) (3.760,1.051345) (3.800,1.058958)
(3.840,1.065998) (3.880,1.072501) (3.920,1.078501) (3.960,1.084032)
(4.000,1.089126)};
 \draw[navy,line width=1.22pt] (.14,4.15)--(.40,4.15) node[right,black] {Gain \(1\), step \(\gamma^{3/2}\)};
 \draw[rust,dashed,line width=1.17pt] (.14,3.60)--(.40,3.60) node[right,black] {Gain \(1/2\), step \(\gamma\)};
 \fill[navy] (2,.751634) circle (1.9pt);
 \fill[rust] (2,.1870748) circle (1.9pt);
 \draw[navy,thin] (2,.751634)--(1.78,1.44)--(1.65,1.44) node[left,black] {\(16.34\%\)};
 \draw[rust,thin] (2,.1870748)--(2.41,.201)--(2.59,.201) node[right,black] {\(4.07\%\)};
 \node at (2,-.88) {Limiting value \(s\) of \(NT\gamma^4\) (log scale)};
\end{tikzpicture}
\caption{Effect of lowering the gain or the step size in the log-cosh
example with \(H=2\) and \(N\gamma\to1\). Both curves use gain one
and step size \(\gamma\) as the reference. The markers give the
reductions at \(s=1\).}
\label{fig:retune}
\end{figure}

Figure~\ref{fig:retune} compares the two fractional reductions,
\(56s/(1152+225s)\) for halving the gain and \(225s/(1152+225s)\)
for reducing the step size. Both calculations use stationary averages.
For a deterministic start, Appendix~\ref{app:burn} gives a sufficient
burn-in condition for the critical limit in \eqref{eq:critical}.

\clearpage
\section{Discussion and open questions}\label{sec:ideas}

In the two-client example of the introduction, halving the gain
increases the variance of a single iterate without changing the leading
variance of a long average. Theorem~\ref{thm:invar} explains why this
cancellation across lags holds for quadratic objectives even when the
client Hessians differ. For a common nonlinear objective, the relative
change in total long-run variance measures the departure from this
invariance.

For \(C\ne0\), we have \(\tr L_*>0\). Combining \eqref{eq:u5} with
\eqref{eq:leading} for two positive gains under the assumptions of
Theorem~\ref{thm:windows} gives
\[
 \frac{\tr(\Omega_\alpha-\Omega_\beta)}{\tr\Omega_\beta}
   =\gamma^2\left\{\frac{\tr(NK_N)}{\tr L_*}+O(\sqrt\gamma)\right\}.
\]
Thus the relative change in total long-run variance is at most of
order \(\gamma^2\), uniformly in \(N\), even though the gain can
increase the variance in one direction and decrease it in another
(Example~\ref{ex:indef}).

The effect on mean-square error can be larger because averaging
preserves the stationary mean. In Figure~\ref{fig:retune}, halving
the gain lowers the limiting error solely by reducing the squared
bias, and a smaller step size at unit gain reduces this term further.

\paragraph{Window length and the two time scales.}
The crossover in Section~\ref{sec:quad} depends on \(\lambda T\)
because it is the controls that relax slowly. In Section~\ref{sec:window}
the slower component is the server, and the corresponding variable is
\(\gamma T\). Letting \(\lambda\) and \(\gamma\) vanish together would
allow the two relaxation times to be comparable. The ratio
\(\lambda/\gamma\) would then enter the description of a single window.

Even with both gains fixed, the second-order comparison remains open
when \(T\gamma\) tends to a finite positive constant. Although
\eqref{eq:leading} identifies the leading covariance in this regime,
the term \(1/(T\gamma)\) in \eqref{eq:u5w} no longer vanishes.
Identifying the correction would require retaining the lag dependence
of the higher-order terms until the window weights are applied.

\paragraph{Heterogeneous nonlinear objectives.}
The inversion in \eqref{eq:boundary} uses a fixed response matrix on
each client. When the curvature varies along the local path, the
matrix to be inverted depends on that path. The translation in
Section~\ref{sec:means} removes constant offsets, and
Appendix~\ref{app:perturb} controls the change in the mean for small
Hessian perturbations. Determining the covariance correction for
fixed, distinct nonlinear curvatures remains open. Random client
sampling and state-dependent noise would also require revisiting
the orthogonality between the average and the disagreements used
in the mixed-moment calculation.

\section*{Use of generative AI}
\addcontentsline{toc}{section}{Use of generative AI}
ChatGPT and Codex (OpenAI) assisted with selected steps in the
mathematical derivations, checks of proof arguments, drafting and
editing of the manuscript, and preparation of the \LaTeX{} source
and figures. The authors led the mathematical development and made
all scientific decisions, retaining full responsibility for the work.
\clearpage
\appendix

\section{Stability, exact filters, and moment estimates}\label{app:basic}

Throughout Appendices~\ref{app:basic}--\ref{app:lrc} we work under
the assumptions of Theorem~\ref{thm:uniform} unless otherwise stated.
We first establish a contraction that also applies to the heterogeneous
quadratics of Section~\ref{sec:quad}. Measuring the distance between
two collections of controls by the average of their Euclidean distances
keeps the contraction constants independent of \(N\).

\subsection{Contraction and a common support}

At a single round suppress \(t\), write \(+\) for the new round, and put
\(\eb_j=\avg{\varepsilon_{c,j}}\), \(e_{c,j}=\varepsilon_{c,j}-\eb_j\).
The control update has the equivalent form
\begin{equation}\label{eq:refresh}
 \begin{aligned}
 \xi_c^+&=(1-\lambda)\xi_c-\lambda(E_c+G_c),\qquad
 E_c=H^{-1}\sum_{j=1}^H e_{c,j},\\
 G_c&=H^{-1}\sum_{h=0}^{H-1}
   \left(g_c(\theta_{c,h})-\avg{g_i(\theta_{i,h})}\right).
 \end{aligned}
\end{equation}
This follows by subtracting the averaged local update from each local
update and using the zero sum.

\begin{lemma}[Synchronous contraction]\label{lem:contract}
Suppose \(\mu I\preceq Dg_c\preceq LI\) for every client and let
\eqref{eq:stable} hold. For two states driven by common inputs put
\(d_x=\norm{x-x'}\), \(d_{\xi}=\avg{\norm{\xi_c-\xi'_c}}\), and
\(d_\gamma=\max\{d_x,w_0\gamma d_{\xi}\}\). With \(\rho=1-\mu\gamma\),
\begin{equation}\label{eq:pair}
 d_x^+\le\rho^H d_x+J_0\gamma^2d_{\xi},\qquad
 d_{\xi}^+\le 2\lambda L d_x+
       \{1-\lambda+\lambda L(H-1)\gamma\}d_{\xi} .
\end{equation}
Consequently \(d_\gamma^+\le[1-\min(\mu\gamma,\lambda)/2]d_\gamma\).
\end{lemma}

\begin{proof}
Integrating the Jacobian of \(y\mapsto y-\gamma g_c(y)\) along
a segment gives a Lipschitz constant \(\rho\). Thus the distance
between local iterates at phase \(h\) is at most
\(\rho^h d_x+h\gamma\norm{\xi_c-\xi'_c}\).

For the server, varying the initial model alone gives the endpoint
bound \(\rho^H d_x\). When we vary the controls alone, their direct
increments sum to zero. Only the induced changes in the gradients
remain, with average contribution at most
\(\gamma L\sum_{h<H}h\gamma d_\xi=J_0\gamma^2d_\xi\).
For the controls, centering the gradient differences in
\eqref{eq:refresh} increases their average norm by at most a factor
of two. Applying the phase bound gives the second row of
\eqref{eq:pair}.

In the weighted maximum norm the two row sums are bounded by
\(1-\mu\gamma+J_0\gamma/w_0\) and
\(1-\lambda+\lambda L\gamma(H-1+2w_0)\), respectively.
The choice of \(w_0\) and \eqref{eq:stable} give the stated factor.
\end{proof}

For every \(\lambda>0\), this contraction implies Schur stability in
the linear case. To distinguish the model and control rates uniformly
over \(\lambda\in[\lambda_*,1]\), we further impose
\begin{equation}\label{eq:small}
 \gamma\le\min\{\lambda_*/\mu,\,(8LH)^{-1}\},\qquad
 \rg=1-\mu\gamma/2,\qquad \rf=1-\lambda_*/4.
\end{equation}
The weighted distance then contracts at rate \(\rg\), while the rate
\(\rf\) used for the direct control response in Appendix~\ref{app:influence}
stays bounded away from one. Lemma~\ref{lem:contract} itself applies
under \eqref{eq:stable} even as \(\lambda\downarrow0\).

\begin{lemma}[Invariant set and causal solution]\label{lem:box}
For a common objective satisfying Assumption~\ref{as:f}, put
\(R_\xi=5K_\varepsilon+1\) and \(R_x=(R_\xi+K_\varepsilon)/\mu+1\).
Under \eqref{eq:stable} the set
\(\max_c\norm{\xi_c}\le R_\xi,\ \norm{x}\le R_x\) in the zero-sum space
is invariant and every local iterate stays in the same model ball.
The stationary process for every positive gain is a causal function of
the independent inputs and satisfies
\(\max_{c,h}\norm{w_{c,h}}\le K\gamma\) almost surely. The common quadratic
reference and the model-only \(\FA\) process have the corresponding bounds.
\end{lemma}

\begin{proof}
Write \(M_\xi=\max_c\norm{\xi_c}\). The local model bound follows by
iterating \(\norm{\theta^+}\le\rho\norm{\theta}+\gamma(M_\xi+K_\varepsilon)\)
within a round. A comparison of any two clients from the common starting
point gives \(\norm{\theta_{c,h}-\theta_{i,h}}\le2h\gamma(M_\xi+K_\varepsilon)\).
It follows that
\(\norm{G_c}\le L(H-1)\gamma(M_\xi+K_\varepsilon)\).
Since \(L(H-1)\gamma\le1/2\) and \(\norm{E_c}\le2K_\varepsilon\),
\eqref{eq:refresh} preserves the control bound. The pairwise
estimate also bounds \(w_{c,h}\).

Start from zero at round \(-m\) with a fixed two-sided array. At any
fixed time the resulting states are Cauchy as \(m\to\infty\), by the
common bound and Lemma~\ref{lem:contract}. The limit is equivariant under
time shifts and gives the claimed stationary solution. Coupling an arbitrary
initial state to this solution contracts their finite initial distance to
zero almost surely. This proves uniqueness even among invariant laws
without a moment assumption, by testing bounded Lipschitz functions.
For \(\FA\) the model distance contracts by \(\rho^H\).
\end{proof}

\subsection{Phase averages and the centralized comparison}

A centralized update driven by the same noise as the client average
lets us separate the effect of disagreement from that of the noise.
Index the local steps by \(n=tH+h\), identifying
the end of one round with the next start. For a smooth vector function
\(b\), write
\[
 \mathcal J_b(Y,w)=\avg{b(Y+w_c)}-b(Y).
\]
The linear term in the Taylor expansion sums to zero because
\(\avg{w_c}=0\). Hence Lemma~\ref{lem:box} gives
\(\norm{\mathcal J_g}\le K\gamma^2\) on the invariant set. With
\(F_g(y)=y-\gamma g(y)\), the client mean and its centralized
counterpart \(z\) satisfy
\begin{align}
 Y_{n+1}^\lambda&=F_g(Y_n^\lambda)-\gamma\eb_{n+1}
               -\gamma\mathcal J_g(Y_n^\lambda,w_n^\lambda),\label{eq:phase}\\
 z_{n+1}&=F_g(z_n)-\gamma\eb_{n+1}.\label{eq:z}
\end{align}
We take \(z\) stationary on this finer time scale, since the inputs
\(\eb_n\) have the same law at every step. The federated process
restarts each local trajectory at the server every \(H\) steps, so
its stationary law at phase \(h\) may depend on \(h\).

\begin{lemma}[Amplitude and matched displacement]\label{lem:amp}
For \(2\le p\le6\), uniformly in the phase,
\begin{align}
 \norm{z_n}_{L^p}&\le K\sqrt{\gamma/N},&
 \norm{Y_n^\lambda-z_n}_{L^\infty}&\le K\gamma^2,\label{eq:amp1}\\
 \norm{\Delta Y_{t,h}}_{L^\infty}&\le K\gamma^2,&
 \norm{\Delta Y_{t,h}-\Delta x_t}_{L^\infty}&\le K\gamma^3 .
 \label{eq:amp2}
\end{align}
These bounds hold for all positive gains and for \(\FA\).
\end{lemma}

\begin{proof}
For even \(p=2,4,6\), independence, centering, and boundedness give
\(\E\norm{\eb}^p\le K_p N^{-p/2}\). In a coordinate expansion each
surviving client index occurs at least twice. Intermediate orders follow
by interpolation. In \(\norm{F_g(z)-\gamma\eb}^p\) the terms of degree one in
the fresh noise have conditional mean zero. By stationarity,
\[
 (1-\rho^p)\E\norm{z}^p
   \le K_p\sum_{j=2}^p\gamma^j N^{-j/2}\E\norm z^{p-j}.
\]
Induction using \(1-\rho^p\ge\mu\gamma\) gives the moment bound.
Subtracting \eqref{eq:z} from \eqref{eq:phase} cancels the innovation.
The remaining forcing has size at most \(K\gamma^3\) at each phase,
so the pathwise distance is bounded by \(K\gamma^3/(1-\rho)\).
Both gains use the same \(z\), which also gives the bound on
\(\Delta Y\). Within one round, the change from \(\Delta x_t\)
is the sum of at most \(H\) increments, each bounded by
\(\gamma(L\norm{\Delta Y}+K\gamma^2)\).
\end{proof}

\subsection{Linear filters and exact nonlinear equations}\label{app:filters}

The centralized process controls the size of the iterates, whereas
the lag covariances depend on how each local innovation propagates
across rounds. With \(h\) indexing the phase and \(j\) the innovation,
define
\[
 S_h=\sum_{l=0}^{h-1}P^l,\quad W_h=P^{H-1-h},\quad U_j=P^{H-j},\quad
 R_\lambda=I-(\lambda/H)S_H,\quad \eta_t=-\gamma\sum_{j=1}^H U_j\eb_{t,j}.
\]
Here \(S_0=0\), \(P=I-\gamma A,\ R=P^H,\ M=I-R\), as in
Section~\ref{sec:overview}. Since \(S_H/H=I+O(\gamma)\) has eigenvalues
in \([1/2,1]\) for small steps,
\[
 \norm{R_\lambda}\le1-\lambda/2,\qquad
 \norm R\le\rho^H,\qquad
 \mathcal H_\gamma=\gamma M^{-1}=A^{-1}/H+O(\gamma).
\]
Write \(m(y)=g(y)-Ay\) and
\(m^\circ_{c,h}=m(\theta_{c,h})-\avg{m(\theta_{i,h})}\).
The average of \(m\) drives the server, while its centered part drives
the controls. Unrolling \eqref{eq:map} gives the following identities,
where we suppress the gain index on the right when unambiguous,
\begin{equation}\label{eq:filters}
\begin{aligned}
 x_{t+1}&=Rx_t+\eta_t-\gamma F_t,\qquad
        F_t=\sum_{h=0}^{H-1}W_h\avg{m(\theta_{c,t,h})},\\
 w_{c,h}&=-\gamma S_h\xi_{c,t}-\gamma\sum_{j=1}^h P^{h-j}e_{c,j}
                     -\gamma\sum_{l=0}^{h-1}P^{h-1-l}m^\circ_{c,l},\\
 \xi_{c,t+1}&=R_\lambda\xi_{c,t}
          -\frac{\lambda}H\sum_{j=1}^H U_j e_{c,j}
          -\frac{\lambda}H\sum_{h=0}^{H-1}W_h m^\circ_{c,h}.
\end{aligned}
\end{equation}
For the quadratic reference \(m=0\) the stationary solution is
\begin{equation}\label{eq:ref}
\begin{aligned}
 X_t&=-\gamma\sum_{l\ge1}R^{l-1}\sum_{j=1}^HU_j\eb_{t-l,j},&
 Y^0_{t,h}&=P^h X_t-\gamma\sum_{j=1}^hP^{h-j}\eb_{t,j},\\
 \xi_{c,t}^{\lambda,0}
   &=-\frac\lambda H\sum_{l\ge1}R_\lambda^{l-1}\sum_{j=1}^HU_j e_{c,t-l,j},&
 w_{c,t,h}^{\lambda,0}
   &=-\gamma S_h\xi_{c,t}^{\lambda,0}-\gamma\sum_{j=1}^hP^{h-j}e_{c,t,j}.
\end{aligned}
\end{equation}
The superscript \(0\) denotes linearization of the gradient at a
positive gain. All filters converge absolutely. The processes \(X\)
and \(Y^0\) are common to both gains and depend only on the average
innovations, while the linear disagreements depend on the centered
innovations. Since \(\Cov(\eb_j,e_{c,j})=C/N-C/N=0\), the two families
are uncorrelated at every lag. This orthogonality eliminates two of
the pairings in the fourth-moment calculation of
Appendix~\ref{app:lrc}.

To compare disagreements with their linear approximations, use local
Lipschitz continuity and Lemma~\ref{lem:box} to bound
\(\norm{m^\circ_{c,h}}\le K\gamma\). Summing the last filter in
\eqref{eq:filters} gives, for every positive gain,
\begin{equation}\label{eq:werr}
 \max_c\norm{\xi_c^\lambda-\xi_c^{\lambda,0}}_{L^\infty}\le K\gamma,
 \qquad
 \max_{c,h}\norm{w_{c,h}^\lambda-w_{c,h}^{\lambda,0}}_{L^\infty}
       \le K\gamma^2,
\end{equation}
since \(\lambda\sum_{l\ge0}(1-\lambda/2)^l=2\).
Both disagreement arrays are \(O(\gamma)\), so their empirical
second moments differ by \(O(\gamma^3)\) pathwise.

\section{Replacing one innovation and summing over lags}\label{app:influence}

The pathwise bounds in Appendix~\ref{app:basic} control the size of
one observation. For a time average we also need the duration of
its dependence on earlier noise. We measure this dependence by
replacing one innovation and tracking its effect at each later lag.

\subsection{A covariance inequality for independent input blocks}

Replace the innovation with label \(i=(c,s,j)\) by the same
independent copy in every coupled solution. Denote the new output
by \(U^{[i]}\) and write \(\di U=U-U^{[i]}\). A replacement in round
\(s\) can affect a phase of that round even though it cannot affect
the starting model \(x_s\). We therefore include lag zero and call
a nonnegative sequence \(k\) supported on the nonnegative integers
an \(L^p\) bound for \(U\) if
\begin{equation}\label{eq:kernel}
 \norm{\di U_t}_{L^p}\le K k_{t-s}/N
\end{equation}
for every label. For a client collection we take the average of the
individual norms inside the \(L^p\) norm. A pathwise bound means
\(p=\infty\). Define \(\rone{k}=\sum_l k_l\),
\(\rw{k}=\sum_l l k_l\), and \(|k|_2^2=\sum_l k_l^2\). Convolution
satisfies
\[
 \rone{k*b}=\rone{k}\rone{b},\qquad
 \rw{k*b}=\rw{k}\rone b+\rone k\rw b .
\]

\begin{lemma}[Summation over labels]\label{lem:proj}
Suppose stationary causal outputs \(U,V\) of fixed dimension have
\(L^2\) bounds \(k,b\) as in \eqref{eq:kernel}. Then
\begin{align}
 \sum_{m\in\Z}\norm{C_{UV}(m)}_F
   &\le \frac K N\rone{k}\rone b,\label{eq:sumproj}\\
 \sum_{m\in\Z}|m|\norm{C_{UV}(m)}_F
   &\le\frac K N(\rw{k}\rone b+\rone k\rw b).\label{eq:wproj}
\end{align}
For an interval \(I\) of \(T\) rounds,
\begin{equation}\label{eq:young}
 \E\bignorm{\sum_{t\in I}(U_t-\E U_t)}^2
    \le\frac K N\min\{T\rone k^2,T^2|k|_2^2\}.
\end{equation}
\end{lemma}

\begin{proof}
Enumerate all original independent labels by the positive integers.
Let \(\cF_i\) be the sigma field through the \(i\)-th original label,
excluding the independent copies. The martingale increment of a
square-integrable function of the array is
\[
 \mathcal P_i U=\E[U\mid\cF_i]-\E[U\mid\cF_{i-1}]
              =\E[U-U^{[i]}\mid\cF_i].
\]
Independence integrates out the replaced label in the second term. The
partial sums converge in \(L^2\) to \(U-\E U\), and distinct increments
are cross-orthogonal. Cauchy--Schwarz therefore gives
\[
 \norm{C_{UV}(m)}_F\le\sum_i\norm{\di U_0}_{L^2}\norm{\di V_m}_{L^2}
 \le\frac{KH}N\sum_{s\in\Z} k_{-s}b_{m-s}.
\]
The factor \(H/N\) results from summing \(NH\) products of size
proportional to \(N^{-2}\) in each round. Set \(l=-s,\ j=m-s\).
On the support, \(|m|=|j-l|\le j+l\), so summing first without
and then with this weight gives \eqref{eq:sumproj} and
\eqref{eq:wproj}. For the interval sum, the same projections give
\((K/N)\sum_s(\sum_{t\in I}k_{t-s})^2\). Applying Young's convolution
inequality with the interval indicator in \(\ell^2\) or \(\ell^1\)
gives the two bounds in \eqref{eq:young}.
\end{proof}

For absolutely summable covariances the seminorm
\(\norm U_{\LR}^2=\tr\calS(U,U)\) has a useful interpretation.
By \eqref{eq:bartlett} it is the limiting second moment of the
centered partial sum divided by the number of rounds. Applying
Cauchy--Schwarz to the partial sums and then passing to the limit
gives \(\norm{\calS(U,V)}_F\le\norm U_{\LR}\norm V_{\LR}\).
In particular, \eqref{eq:sumproj} gives
\(\norm U_{\LR}\le K\rone{k}/\sqrt N\).

\subsection{Separating the model and disagreement responses}

The response to a single input has three parts. There is an immediate
change in the affected round, a slow response of the server, and a
fast response of the controls. For lag \(\ell=t-s\), their respective
bounds are built from
\[
 \iota_\ell=\ind_{\{\ell=0\}},\qquad
 a_\ell=\gamma\rg^{(\ell-1)_+}\ind_{\{\ell\ge0\}},\qquad
 p_\ell=\rf^{\ell-1}\ind_{\{\ell\ge1\}} .
\]
By \eqref{eq:small}, \(a\) and \(p\) both have bounded sums but
their first moments differ in scale, with \(\rw a=O(\gamma^{-1})\)
and \(\rw p=O(1)\). Successive applications of the two recursions
give the convolution kernels
\begin{equation}\label{eq:allkernels}
 \begin{aligned}
 \kb&=\gamma(\iota+p)*(\iota+\gamma a),&
 \kc&=a*(\gamma^2 a+\gamma\kb),\\
 \kd&=\gamma(\iota+p)*(\gamma a+\kb),&
 \ke&=\sqrt\gamma\,a*a .
 \end{aligned}
\end{equation}

\begin{lemma}[Influence estimates]\label{lem:influence}
Uniformly over phases and allowed positive gains, the following bounds
hold in the sense of \eqref{eq:kernel}.
\begin{center}
\small
\begin{tabular}{@{}lll@{}}
\toprule
Output & Bound & Norm\\
\midrule
\(x_t,Y_{t,h},(\theta_{c,t,h})_c,X_t,Y^0_{t,h}\) & \(a\) & pathwise\\
\((w_{c,t,h})_c,(w^{\lambda,0}_{c,t,h})_c\) & \(\kb\) & pathwise\\
\(\Delta x_t,\Delta Y_{t,h}\) & \(\kc\) & pathwise\\
\((w^\lambda_{c,t,h}-w^{\lambda,0}_{c,t,h})_c\)& \(\kd\) & pathwise\\
\(Y^\lambda_{t,h}-Y^0_{t,h}\)& \(\ke\)& \(L^2\)\\
\(F_t^\lambda\)& \(\sqrt\gamma\, a\)& \(L^2\)\\
\bottomrule
\end{tabular}
\end{center}
In particular,
\begin{equation}\label{eq:ksums}
 \begin{aligned}
 \rone{\kb}+\rw{\kb}&\le K\gamma,&
 \rone{\kc}+\rone{\kd}&\le K\gamma^2,\\
 \rw{\kc}&\le K\gamma,&
 \norm{\kc}_\infty&\le K\gamma^3,\qquad \rone{\ke}\le K\sqrt\gamma.
 \end{aligned}
\end{equation}
\end{lemma}

\begin{proof}
\emph{Initial propagation.}
In round \(s\) one local endpoint changes by at most \(2K_\varepsilon\gamma\).
Thus the new server changes by at most \(2K_\varepsilon\gamma/N\) and
the average control distance by at most \(4\lambda K_\varepsilon/(NH)\).
The post-round weighted distance is \(O(\gamma/N)\).
Lemma~\ref{lem:contract} and its phase bound now give the first row,
including round \(s\) by the direct local estimate.

\emph{Fast response.}
For any smooth map \(b\) on the relevant ball, the centered collection
\(b(Y+w_c)-\avg{b(Y+w_i)}\) changes in average norm by at most
\[
 2\sup\norm{Db}\avg{\norm{w_c-w'_c}}+K\gamma\norm{Y-Y'}.
\]
For the second term subtract the common difference \(b(Y)-b(Y')\)
before centering and use bounded \(D^2b\) and \(\norm{w'_c}\le K\gamma\).
Set \(d^\xi_t=\avg{\norm{\di\xi_{c,t}}}\) and
\(d^w_{t,h}=\avg{\norm{\di w_{c,t,h}}}\). In the centered local update,
\[
 d^w_{t,h+1}\le(1+2L\gamma)d^w_{t,h}+\gamma d^\xi_t+
                    K\gamma(\gamma a_\ell+\iota_\ell)/N,\qquad d^w_{t,0}=0.
\]
With \(F_H=H\exp(2L\gamma H)\), iteration over one round and substitution
in \eqref{eq:refresh} give
\begin{align*}
 \max_{h\le H} d^w_{t,h}
 &\le F_H\gamma\{d^\xi_t+K(\gamma a_\ell+\iota_\ell)/N\},\\
 d^\xi_{t+1}&\le (1-\lambda+2\lambda L F_H\gamma)d^\xi_t
                          +K(\gamma a_\ell+\iota_\ell)/N .
\end{align*}
By \eqref{eq:small}, \(2L F_H\gamma\le e^{1/4}/4<1/2\).
The multiplier of \(d^\xi_t\) is at most \(1-\lambda_*/2\le\rf\).
Since \(d^\xi_s=0\), summing over past rounds gives \(\kb\) in
\eqref{eq:allkernels}. The argument includes the quadratic
reference.

\emph{Difference between gains.}
The extra power of \(\gamma\) in the bound for the coupled difference
comes from the cancellation of the linear disagreement. For a \(C^3\)
map \(b\), differentiating the Jensen difference gives
\begin{equation}\label{eq:jdiff}
 \norm{\mathcal J_b(Y,w)-\mathcal J_b(Y',w')}
  \le K\gamma^2\norm{Y-Y'}+K\gamma\avg{\norm{w_c-w'_c}} .
\end{equation}
For the derivative in \(Y\), the terms linear in \(w_c\) cancel.
For a zero-sum change in \(w\), we can subtract \(Db(Y)\) from each
coefficient. Integration along the segments joining the two arguments
preserves the zero-sum constraint.

In the difference \(F_g(Y^\beta+\Delta Y)-F_g(Y^\beta)\), changing the
increment costs at most \(\rho\norm{\di\Delta Y}\). Shifting the base
with the altered increment fixed costs at most
\(K\gamma\norm{\Delta Y^{[i]}}\norm{\di Y^\beta}\), by bounded \(D^2g\).
Apply Lemma~\ref{lem:amp} and \eqref{eq:jdiff} to both paths in
\eqref{eq:phase}. The matched fresh noises cancel exactly and
\[
 \norm{\di\Delta Y_{n+1}}
 \le\rho\norm{\di\Delta Y_n}+
       \frac{K\gamma}N(\gamma^2 a_\ell+\gamma\kb_\ell).
\]
A forcing in round \(r\le t\) traverses at least \(H(t-r-1)_+\) intervening
phase steps. Thus the filter \(\gamma\rho^{H(t-r-1)_+}\) is bounded by
\(a_{t-r}\), and there are only \(H\) forcings per round. This proves
the bound \(\kc\).

\emph{Errors relative to the quadratic path.}
The centered estimate with \(b=m\) bounds \(\avg{\norm{\di m^\circ_{c,h}}}\)
by \(K(\gamma a_\ell+\kb_\ell)/N\). In the difference of the control filters in
\eqref{eq:filters} the fresh noise cancels. The remaining fast
geometric sum followed by a phase step yields \(\kd\), including the
same-round term.

For the mean path, \(\norm{Dm(y)}\le K\norm y\).
Join each original and replaced local iterate by a segment. The maximum
local norm along it is bounded by the sum of the two phase mean norms
plus \(K\gamma\), which has \(L^2\) norm at most
\(K(\sqrt{\gamma/N}+\gamma)\) by Lemma~\ref{lem:amp}.
Multiplication by the pathwise average replacement bound for \(\theta\)
gives \(u a\) for \(\avg{m(\theta_{c,h})}\) and \(F_t\), where
\(u=\sqrt{\gamma/N}+\gamma\). In particular \(u\le2\sqrt\gamma\).
The phase recursion for \(Y-Y^0\) filters the former forcing by \(P\)
with prefactor \(\gamma\), giving \(\ke\) by the same phase summation.
This step also works with zero controls.

Finally, convolution and the sums for \(a,p\) give
\eqref{eq:ksums}, using
\(\norm{\kc}_\infty\le\norm a_\infty(\gamma^2\rone a+\gamma\rone{\kb})\).
\end{proof}

\subsection{Consequences for stationary windows and displacements}

Bilinearity gives
\(\Delta C(k)=C_{\Delta x,x^\alpha}(k)+C_{x^\beta,\Delta x}(k)\).
Each term contains one copy of \(\Delta x\), so we can use its
smaller response kernel \(\kc\) for one input and \(a\) for the
other. Lemma~\ref{lem:proj} and the sums in \eqref{eq:ksums} then
give both bounds in \eqref{eq:weighted}. Using \(a\) for both inputs
also proves absolute summability at each gain.

The same argument controls the fluctuations of the mean displacement
at a single time. Since
\(|\kc|_2^2\le\norm{\kc}_\infty\rone{\kc}\le K\gamma^5\),
the one-round case of \eqref{eq:young} gives
\begin{equation}\label{eq:center}
 \norm{\Delta Y_{t,h}-\E\Delta Y_{t,h}}_{L^2}
      \le K\gamma^{5/2}/\sqrt N .
\end{equation}
This estimate centers the displacement at its expectation.
Appendix~\ref{app:lrc} computes that expectation using the following
bounds on the disagreement moments.

Write \(Q=\avg{w_cw_c^\top}\), \(Q^0=\avg{w_c^0(w_c^0)^\top}\), and
\(R^{(3)}=\avg{w_c^{\otimes3}}\) at a fixed phase and gain.
Using \(Z_c=w_c-w_c^0\) gives the exact expansion
\(Q-Q^0=\avg{Z_cw_c^\top+w_c^0Z_c^\top}\). The product difference
identity, \eqref{eq:werr}, and Lemma~\ref{lem:influence} yield
\begin{equation}\label{eq:qbounds}
\begin{array}{c|c|c}
 \text{quantity}&\text{pathwise size}&\text{pathwise replacement bound}\\ \hline
 Q,\ Q^0 & O(\gamma^2)&\gamma\kb\\
 Q-Q^0   & O(\gamma^3)&\gamma\kd+\gamma^2\kb\\
 R^{(3)} & O(\gamma^3)&\gamma^2\kb
\end{array}
\end{equation}
As in \eqref{eq:kernel}, the third column suppresses \(K/N\).
The pathwise bounds allow us to estimate products with the phase
mean even though those factors can be dependent.

\section{Proof of the uniform nonlinear expansion}\label{app:lrc}

In the decomposition \eqref{eq:master}, the coefficient of
\(\calS(X,\Delta F)\) depends on the shift in the stationary mean.
We compute that shift from the dispersion of the linearized clients,
then use it to center the terms in the covariance calculation.

\subsection{Reference dispersion and the mean shift}

From \eqref{eq:ref} the covariance of any reference control is
\begin{equation}\label{eq:controlcov}
 V_\lambda=(1-1/N)\frac{\lambda^2}{H^2}
 \sum_{l\ge0}R_\lambda^l
      \left(\sum_{j=1}^H U_jCU_j^\top\right)(R_\lambda^l)^\top
 =(1-1/N)\frac{\kappa_\lambda}H C+O(\gamma).
\end{equation}
For the expansion in \eqref{eq:controlcov}, replace \(U_j\) by \(I\)
and \(R_\lambda\) by \((1-\lambda)I\). The leading term follows from
\(\lambda^2\sum_{l\ge0}(1-\lambda)^{2l}=\kappa_\lambda\).
Here \(U_j=I+O(\gamma)\), and
\(\norm{R_\lambda-(1-\lambda)I}\le K\lambda\gamma\). Telescoping the
\(l\)-th powers for \(l\ge1\) bounds their difference by
\(K\lambda\gamma l(1-\lambda/2)^{l-1}\). After multiplication by
\(\lambda^2\), the resulting geometric sum contributes \(O(\gamma)\)
uniformly over \(0<\lambda\le1\).

In the linear disagreement, the initial control is independent of
the fresh innovations. Their contribution to the second moment is
the same at both gains, so subtraction leaves
\begin{equation}\label{eq:eh}
 E_h:=\E\Delta Q_h^0=\gamma^2 S_h(V_\alpha-V_\beta)S_h^\top,\qquad
 \frac12\sum_{h=0}^{H-1}E_h=\gamma^2 Hq_N C+O(\gamma^3).
\end{equation}
Using \(S_h=hI+O(\gamma)\) gives \eqref{eq:intuition}.

The dispersion difference contributes directly to the forcing through
the quadratic part of the gradient. At the next step of the expansion,
we also need its interaction with the local mean and the shift of
that mean. We separate these contributions by defining
\begin{equation}\label{eq:gj}
 \begin{aligned}
 G_t&=\tfrac12\sum_{h<H}W_h\cT[\Delta Q^0_{t,h}],\\
 J_t&=\sum_{h<H}W_h
    \{\gamma^2\cT[Y^0_{t,h},v_N]+\tfrac12\cB[Y^0_{t,h},\Delta Q^0_{t,h}]\}.
 \end{aligned}
\end{equation}
Here and below \(h<H\) means \(h=0,\ldots,H-1\).

Only \(G\) contributes to the leading mean shift. Expanding about
\(Y\) gives
\(\mathcal J_m(Y,w)=\cT[Q]/2+O(\gamma^2(\norm Y+\gamma))\), since
\(\norm{D^2m(Y)-\cT}\le K\norm Y\). For the part evaluated at the
mean itself we have
\[
 \norm{m(Y^\alpha)-m(Y^\beta)}
   \le K(\norm{Y^\alpha}+\norm{Y^\beta})\norm{\Delta Y}.
\]
By Lemma~\ref{lem:amp} and \eqref{eq:qbounds} this proves
\(\norm{\Delta F-G}_{L^2}\le K\gamma^{5/2}\). Taking stationary
expectations in \eqref{eq:filters} yields
\[
 \E\Delta x=-\mathcal H_\gamma\E\Delta F
 =-\{A^{-1}/H+O(\gamma)\}
       \{\gamma^2 Hq_N\cT[C]+O(\gamma^{5/2})\}
 =\gamma^2v_N+O(\gamma^{5/2}).
\]
This proves \eqref{eq:meanpaired}. At an intermediate phase we
combine the within-round bound in \eqref{eq:amp2} with the centered
fluctuation estimate \eqref{eq:center}. The latter carries
an extra factor \(N^{-1/2}\), while the error in the expectation is
\(O(\gamma^{5/2})\). Together they give
\begin{equation}\label{eq:disp}
 \norm{\Delta Y_{t,h}-\gamma^2v_N}_{L^2}\le K\gamma^{5/2}.
\end{equation}

\subsection{Time-summed error in the forcing}\label{app:remainder}

\begin{lemma}[Remainder after the two leading terms]\label{lem:seven}
For \(\cR=\Delta F-G-J\),
\begin{equation}\label{eq:rem}
 \norm{\cR}_{\LR}\le K\gamma^{5/2}/\sqrt N,\quad
 \norm G_{\LR}+\norm J_{\LR}\le K\gamma^2/\sqrt N,\quad
 \norm{F^\beta}_{\LR}\le K\sqrt{\gamma/N}.
\end{equation}
In fact \(\cR\) has an \(L^2\) replacement bound whose sum is at most
\(K\gamma^{5/2}\).
\end{lemma}

\begin{proof}
By \eqref{eq:qbounds}, boundedness on the invariant set, and
Lemma~\ref{lem:influence}, the replacement bounds for \(G,J,F^\beta\)
are \(\gamma\kb,\ \gamma^2a+\gamma\kb,\ \sqrt\gamma\,a\), respectively.
Summing them and applying Lemma~\ref{lem:proj} gives the last two
estimates of \eqref{eq:rem}.

For the first estimate, we must control the sum of the replacement
bounds for the terms left after subtracting \(G\) and \(J\).
Write
\[
 s(y)=m(y)-\tfrac12\cT[y,y]-\tfrac16\cB[y,y,y].
\]
On the common enlarged ball, Taylor's formula gives
\(\norm{D^j s(y)}\le K\norm y^{4-j}\), \(0\le j\le3\).
For each phase and gain we have the exact decomposition
\begin{equation}\label{eq:seven}
 \begin{aligned}
 \avg{m(Y+w_c)}
   ={}&\tfrac12\cT[Y,Y]+\tfrac12\cT[Q]
       +\tfrac16\cB[Y,Y,Y]+\tfrac12\cB[Y,Q]\\
    &+\tfrac16\cB[R^{(3)}]+s(Y)+\mathcal J_s(Y,w).
 \end{aligned}
\end{equation}
The contraction with \(R^{(3)}\) uses three indices. We treat the
seven terms in \eqref{eq:seven} in order, taking the difference
between gains and subtracting the corresponding part of \eqref{eq:gj}.
Each bound below suppresses \(K/N\) as in \eqref{eq:kernel}.

For products and multilinear contractions we use
\(\di(UV)=(\di U)V+U^{[i]}\di V\). A pathwise estimate on one factor
allows us to take the \(L^2\) norm of the other without any independence
assumption. The replaced path has the same marginal law as the
original one.

\begin{enumerate}[label=\textup{(\arabic*)}]
\item \emph{Quadratic mean.}
Let \(Y_*=(Y^\alpha+Y^\beta)/2\) and \(r_Y=\Delta Y-\gamma^2v_N\).
After removing the first summand of \(J\) the remainder here is
\[
 \cT[Y_*,r_Y]+\gamma^2\cT[Y_*-Y^0,v_N].
\]
The two factors in the first product are controlled by
Lemma~\ref{lem:amp} and \eqref{eq:disp}. Replacing one input in
\(r_Y\) gives the same bound \(\kc\) as in \(\Delta Y\), since \(v_N\)
is deterministic. The second product uses the bound \(\ke\) for the
difference from the linearized path. Together these give
\(\gamma^{5/2}a+\sqrt\gamma\,\kc+\gamma^2\ke\).

\item \emph{Quadratic disagreement.}
After subtracting \(G\), we apply \eqref{eq:qbounds} to
\(\cT[\Delta(Q-Q^0)]/2\) to obtain \(\gamma\kd+\gamma^2\kb\).

\item \emph{Cubic mean.}
Each of the three products in the difference of cubes contains one
factor \(\Delta Y\) and two mean factors. If the replacement acts on
\(\Delta Y\), the product of the two means is \(O(\sqrt\gamma)\) in
\(L^2\) by compactness and Lemma~\ref{lem:amp}. If it acts on either
mean, we use the pathwise \(O(\gamma^2)\) bound on \(\Delta Y\) and
the \(L^2\) bound on the other mean. The sum is
\(\sqrt\gamma\,\kc+\gamma^{5/2}a\).

\item \emph{Mean times disagreement.}
After removing the second summand of \(J\), take the difference across
gains of
\[
 \tfrac12\cB[Y-Y^0,Q^0]+\tfrac12\cB[Y,Q-Q^0].
\]
The first product uses \(\norm{Q^0}\le K\gamma^2\) and
\(\norm{Y-Y^0}_{L^2}\le K\sqrt\gamma\). The second uses compactness of \(Y\)
and the pathwise \(O(\gamma^3)\) bound on \(Q-Q^0\).
The sum of bounds is
\(\gamma^2\ke+\gamma^{3/2}\kb+\gamma^3 a+\gamma\kd+\gamma^2\kb\).

\item \emph{Cubic disagreement.}
The last row of \eqref{eq:qbounds} gives \(\gamma^2\kb\).

\item \emph{Taylor remainder at the mean.}
Write the difference of the remainders as the integral of
\(Ds(Y^\beta+t\Delta Y)\Delta Y\) over \(0\le t\le1\).
When the replacement acts on \(\Delta Y\), the \(L^2\) norm of the
derivative is \(O(\sqrt\gamma)\). For a change in its argument,
integrate \(D^2s\) along the segment joining the original and
replaced arguments. Every point on that segment is a convex
combination of bounded means of \(L^2\) size \(O(\sqrt\gamma)\),
so \(D^2s\) has the same bound. Together with the pathwise
\(O(\gamma^2)\) bound on \(\Delta Y\), this gives
\(\sqrt\gamma\,\kc+\gamma^{5/2}(a+\kc)\).

\item \emph{Taylor remainder in the Jensen difference.}
Differentiate \(\mathcal J_s\) as in \eqref{eq:jdiff}. The mean
derivative is bounded by \(K\gamma^2(\norm Y+\gamma)\), using the
cancellation of the linear term in \(Ds(Y+w_c)\) and the bound on
\(D^3s\). On zero-sum disagreement changes the derivative is bounded in
the average norm by \(K\gamma(\norm Y+\gamma)^2\), after subtracting
\(Ds(Y)\) and bounding \(D^2s\). Along the replacement segment both
\(\norm Y+\gamma\) and its square are \(O(\sqrt\gamma)\) in \(L^2\)
by compactness. This gives \(\gamma^{5/2}a+\gamma^{3/2}\kb\).
\end{enumerate}

Summing over the lag using \eqref{eq:ksums} gives \(O(\gamma^3)\)
for the two pure disagreement terms (2) and (5), and
\(O(\gamma^{5/2})\) for each of the other five terms. The matrices
\(W_h\) are bounded and \(H\) is fixed, so the sum of the replacement
bounds for \(\cR\) is \(O(\gamma^{5/2})\). Applying \eqref{eq:sumproj}
to \(\cR\) with itself and taking the square root yields the factor
\(1/\sqrt N\) in \eqref{eq:rem}.
\end{proof}

\subsection{Evaluating the linear-filter products}

Lemma~\ref{lem:seven} reduces the coefficient calculation to the
cross-covariances of \(X\) with \(G\) and \(J\). We first compute the
pairing of \(X\) with the linearized phase mean \(Y_h^0\). Expanding
the filters in \eqref{eq:ref}, only products with a common input
survive. Absolute summability permits summation over all shifts, so
each filter contributes the sum of its impulse matrices. For an input
\(\eb_{t,j}\) these sums for \(X\) and \(Y^0_h\) are, respectively,
\[
 -\gamma M^{-1}U_j,\qquad
 -\gamma P^h M^{-1}U_j-\gamma\ind_{\{j\le h\}}P^{h-j},
\]
where the second term is omitted when \(j>h\). Both equal
\(-A^{-1}/H+O(\gamma)\). The \(H\) phase-average inputs in each round have
covariance \(C/N\) and are independent, so
\begin{equation}\label{eq:lhat}
 \widehat L_h:=\calS(X,Y_h^0)=L_N+O(\gamma/N),\qquad
 \calS(X,X)=L_N+O(\gamma/N).
\end{equation}

Products that involve client disagreements require the individual
innovation labels. Fix the phase observable at round zero and sum
over the time of \(X_t\). For \(i=(r,s,j)\), denote the impulse
coefficients in \(X_t,Y^0_{0,h},w_{c,0,h}^{\lambda,0}\) by
\(a_{t,i},d_i,v_{c,i}\), respectively. Centering over clients introduces
the coefficient \(b_{cr}=\ind_{\{c=r\}}-1/N\).
The server coefficient \(a_{t,i}\) is zero for \(t\le s\),
and otherwise equals \(-\gamma R^{t-s-1}U_j/N\).
For \(s=-l,\ l\ge1\), the last coefficient is \(b_{cr}B_{h,l,j}^\lambda\),
where
\begin{equation}\label{eq:impulse}
 B_{h,l,j}^\lambda=\gamma\frac{\lambda}H S_hR_\lambda^{l-1}U_j,\quad
 D_j^X:=\sum_t a_{t,i}=-\frac{\gamma}N M^{-1}U_j
           =-\frac{A^{-1}}{NH}+O(\gamma/N).
\end{equation}
For \(s=0,\ j\le h\), it equals \(-\gamma b_{cr}P^{h-j}\) and otherwise
is zero. The projection has
\(\sum_r b_{cr}^2=1-1/N\) and
\(N^{-1}\sum_c b_{cr}^2=(1-1/N)/N\). In particular,
\begin{equation}\label{eq:impbound}
 \sup_i\sum_t\norm{a_{t,i}}\le K/N,\quad
 \sup_i\norm{d_i}\le K\gamma/N,\quad
 \sup_c\sum_i\norm{v_{c,i}}^2\le K\gamma^2 .
\end{equation}
For the last inequality sum the geometric powers in
\eqref{eq:impulse} and then the squared projection entries.

\paragraph{Fourth moments.}
The term \(\calS(X,\cB[Y_h^0,\Delta Q_h^0])\) involves four
centered linear forms. In a finite expansion, any label occurring
exactly once gives zero expectation. Grouping the surviving indices
gives three covariance pairings and the fourth cumulant of a single
input. For the terms where all four labels coincide, the cumulant
is the fourth moment less its three covariance products.

Two pairings match an average with a disagreement and hence vanish
by Appendix~\ref{app:filters}. The remaining pairing matches \(X\)
with \(Y^0\) and the disagreements with each other. For either gain
and any client, the norm of the cumulant sum is at most
\[
 K\sum_{t,i}\norm{a_{t,i}}\norm{d_i}\norm{v_{c,i}}^2
 \le K\gamma^3/N^2
\]
by \eqref{eq:impbound} and bounded fourth moments. The bound
and absolute convergence justify truncation followed by passage to the
infinite filters. Averaging over clients and subtracting the two gains gives
\begin{equation}\label{eq:four}
 \calS(X,\cB[Y_h^0,\Delta Q_h^0])
   =\widehat L_h\cB[E_h]^\top+O(\gamma^3/N^2).
\end{equation}
It follows from \eqref{eq:gj} that
\begin{equation}\label{eq:sj}
 \begin{aligned}
 \calS(X,J)
 &=\sum_{h<H}\widehat L_h
       \{\gamma^2\cT[v_N]+\tfrac12\cB[E_h]\}^\top W_h^\top
             +O(\gamma^3/N^2)\\
 &=\gamma^2 H L_ND_N+O(\gamma^3/N).
 \end{aligned}
\end{equation}
The second equality follows from \eqref{eq:eh}, \eqref{eq:lhat},
and \(W_h=I+O(\gamma)\). Symmetry of \(D_N\) removes its transpose.

\paragraph{Third moments.}
For \(\calS(X,\cT[Q^{\lambda,0}_h])\), three centered factors can
have nonzero expectation only if all three labels agree. The
current-round coefficients coincide at the two gains and cancel
on subtraction. For earlier rounds, averaging \(b_{cr}^2\) over
clients gives the following contribution at one gain,
\begin{equation}\label{eq:third}
 \frac{1-1/N}{N}
 \sum_{r=1}^N\sum_{j=1}^H\sum_{l\ge1} D_j^X
     \E\left[\varepsilon_r
        \cT[B^\lambda_{h,l,j}\varepsilon_r,B^\lambda_{h,l,j}\varepsilon_r]^\top
        \right].
\end{equation}
Absolute summability follows also from
\(\sum_{t,i}\norm{a_{t,i}}\norm{v_{c,i}}^2\le K\gamma^2/N\).
Set \(b_l^\lambda=\gamma h\lambda(1-\lambda)^{l-1}/H\), with zeroth
power one. Telescoping the powers as for \eqref{eq:controlcov}
gives
\[
 \norm{B^\lambda_{h,l,j}-b_l^\lambda I}
 \le K\gamma^2\{\rf^{l-1}+\ind_{\{l\ge2\}}(l-1)\rf^{l-2}\}.
\]
Both original and approximating coefficients are at most
\(K\gamma\rf^{l-1}\) in norm. Thus the error in the summed tensor
expectation for each \(r,j\) is \(O(\gamma^3)\). Finally,
\(\sum_l(b_l^\lambda)^2=\gamma^2 h^2\kappa_\lambda/H^2\).
Use the \(H\) phase labels and the expansion of \(D_j^X\) in
\eqref{eq:impulse} to obtain
\[
 \calS(X,\cT[\Delta Q_h^0])=
  -\frac{\gamma^2 h^2}{NH^2}(1-1/N)(\kappa_\alpha-\kappa_\beta)
          A^{-1}M_{3,N}+O(\gamma^3/N).
\]
Since \(\sum_{h<H}h^2=H(H-1)(2H-1)/6\),
\begin{equation}\label{eq:sg}
 \calS(X,G)=-\frac{\gamma^2 q_N}{N}A^{-1}M_{3,N}
               +O(\gamma^3/N).
\end{equation}
The negative sign comes from the innovation in the model recursion.

\subsection{Transfer to the nonlinear process}

The series \(x_t^\lambda-X_t=-\gamma\sum_{l\ge1} R^{l-1}F^\lambda_{t-l}\)
holds by stationarity and \eqref{eq:filters}. All required
cross-covariances are absolutely summable by Lemma~\ref{lem:proj}.
Consequently a shift of either argument has no effect on the bilateral
sum, and multiplication by this filter on the left or right introduces
\(-\mathcal H_\gamma\) or \(-\mathcal H_\gamma^\top\), respectively. Expanding the two
covariances proves \eqref{eq:master}.

By Lemma~\ref{lem:seven} and \eqref{eq:lhat},
\[
 \norm{\calS(X,\cR)}_F+\norm{\calS(F^\beta,\Delta F)}_F
   \le K\gamma^{5/2}/N,\qquad
 \norm{\calS(\Delta F,\Delta F)}_F\le K\gamma^4/N .
\]
Combining \eqref{eq:sj} with \eqref{eq:sg} gives
\[
 \calS(X,\Delta F)=\gamma^2
      \left(HL_ND_N-\frac{q_N}N A^{-1}M_{3,N}\right)
                         +O(\gamma^{5/2}/N).
\]
In \eqref{eq:master}, the response \(\mathcal H_\gamma\) multiplies
this cross-covariance on the right through its transpose and multiplies
the transposed cross-covariance on the left. Using
\(\mathcal H_\gamma=A^{-1}/H+O(\gamma)\) gives \eqref{eq:kn} with
remainder \(O(\gamma^{5/2}/N)\). Since the contractions in
\eqref{eq:coeffa} are uniformly bounded and \(L_N=O(1/N)\), we also
have \(N\norm{K_N}\le K\). This completes the proof of
Theorem~\ref{thm:uniform}.

\section{Fixed client count with an even objective}\label{app:even}

Symmetry improves the argument of Appendix~\ref{app:lrc} at two
points. First, reflecting every innovation sends the stationary
trajectory to its negative by oddness of \(g\) and uniqueness of the
stationary solution. Central symmetry of the innovations therefore
gives zero server mean at either gain. Second, oddness of \(g\)
and the \(C^6\) assumption on \(f\) give
\[
 m(y)=\tfrac16\cB[y,y,y]+s(y),\qquad
 \norm{D^j s(y)}\le K\norm y^{5-j},\quad j=0,1,2 .
\]
In particular \(\norm{D^2g(y)}\le K\norm y\) on the support.
Taylor cancellation improves the Jensen difference to
\(K\gamma^2(\norm Y+\gamma)\). In \(L^p\), \(1\le p\le6\), this is
\(O(\gamma^{5/2})\) by Lemma~\ref{lem:amp}. Sum the difference of
the phase recursions with common noise using the contraction of \(F_g\).
The geometric gain is \(\gamma/(1-\rho)\), so
\begin{equation}\label{eq:evenamp}
 \norm{\Delta x}_{L^p}+\max_h\norm{\Delta Y_h}_{L^p}\le K\gamma^{5/2}.
\end{equation}

The cubic growth of \(m\) gives \(\norm{F^\lambda}_{L^2}=O(\gamma^{3/2})\).
Filtering shows \(\norm{Y_h^\lambda-Y_h^0}_{L^2}=O(\gamma^{3/2})\),
including \(h=0\). Also \(\norm{Dm(y)}\le K\norm y^2\) gives
\(\norm{m^\circ_{c,h}}\le K\gamma(\norm{Y_h}+\gamma)^2\), which has \(L^2\)
norm \(O(\gamma^2)\). The control and disagreement equations of
\eqref{eq:filters} and the fixed fast gap now give successively
\begin{align*}
 \norm{\xi_c^\lambda-\xi_c^{\lambda,0}}_{L^2}&=O(\gamma^2),&
 \norm{w_c^\lambda-w_c^{\lambda,0}}_{L^2}&=O(\gamma^3),\\
 \norm{Q^\lambda-Q^{\lambda,0}}_{L^2}&=O(\gamma^4),&
 \norm{R^{(3),\lambda}-R^{(3),\lambda,0}}_{L^2}&=O(\gamma^5).
\end{align*}
The last two bounds use the pathwise \(O(\gamma)\) bound on disagreements.

Keep the cubic disagreement in the leading polynomial
\[
 \mathcal A_t=\sum_{h<H}W_h
   \{\tfrac12\cB[Y^0_{t,h},\Delta Q^0_{t,h}]
                       +\tfrac16\cB[\Delta R^{(3),0}_{t,h}]\}.
\]
Then \(\Delta F=\mathcal A+\cR_1\), where
\begin{equation}\label{eq:evenrest}
 \norm{\Delta F}_{L^2}=O(\gamma^{5/2}),\qquad
 \norm{\cR_1}_{L^2}=O(\gamma^{7/2}).
\end{equation}
For the difference of the mean cubes, H\"older's inequality gives
\[
 \norm{(Y^\alpha)^{\otimes3}-(Y^\beta)^{\otimes3}}_{L^2}
 \le K\norm{\Delta Y}_{L^6}
       (\norm{Y^\alpha}_{L^6}^2+\norm{Y^\beta}_{L^6}^2).
\]
The error in \(YQ\) is bounded by
\(K\gamma^2\norm{Y-Y^0}_{L^2}+K\norm{Q-Q^0}_{L^2}\).
The \(s(Y)\) difference obeys the mean-cube estimate since
\(\norm{Ds(y)}\le K\norm y^2\) on the ball. The remaining Jensen term
is at most \(K\gamma^2(\norm Y+\gamma)^3\), by the bound on \(D^2s\).
These give \eqref{eq:evenrest}.

The remaining step in the proof of Theorem~\ref{thm:even} is to
sum the lag covariances without losing the improvement in
\eqref{eq:evenrest}. At short lags we can use the \(L^2\) bounds
directly. For the tail we use contraction. Each of
\(U=F^\beta,\Delta F,\cR_1\) is a bounded Lipschitz function of the
joint round state and fresh noise on the invariant set, with constants
uniform in the step size for fixed \(N\). We use the unweighted
maximum of the model and control norms for this Lipschitz bound.
For small \(\gamma\), the map in \eqref{eq:pair} also contracts in
\(\max(d_x,wd_{\xi})\) with \(w=1/(8L)\) at rate \(\rg\).
In this norm the first row sum is at most \(\rho^H+J_0\gamma^2/w\)
and the second at most \(1-\lambda+2w\lambda L+\lambda L(H-1)\gamma\).
Take \(\gamma\le\mu w/(2J_0)\) and \(L(H-1)\gamma\le1/4\).
The maximum client norm satisfies the same estimates.

Replace the joint state at round one by an independent stationary
copy and drive both trajectories by the same future innovations.
At positive lags the copy is independent of \(U_0\). Combining the
contraction estimate for the difference with Cauchy--Schwarz gives
\[
 \norm{C_{UU}(k)}_F\le K\min\{\norm U_{L^2}^2,\rg^{(|k|-1)_+}\}.
\]
Cut the sum at \(\lceil c\lgam/\gamma\rceil\) for \(c\) sufficiently
large, for example \(c=20/\mu\). The geometric tail is \(O(\gamma^9)\).
The short lags and \eqref{eq:evenrest} imply
\[
 \norm{F^\beta}_{\LR}=O(\gamma\sqrt{\lgam}),\quad
 \norm{\Delta F}_{\LR}=O(\gamma^2\sqrt{\lgam}),\quad
 \norm{\cR_1}_{\LR}=O(\gamma^3\sqrt{\lgam}).
\]
In \(\calS(X,\cB[R^{(3),0}])\) all pairings vanish by linear
orthogonality. The remaining fourth cumulant is \(O(\gamma^3)\) by
\eqref{eq:impbound}, since
\(\sum_i\norm{v_{c,i}}^3\le K\gamma\sum_i\norm{v_{c,i}}^2\).
It follows from \eqref{eq:four} that
\(\calS(X,\mathcal A)=\gamma^2 H L_N q_N\cB[C]+O(\gamma^3)\).
The preceding seminorm bounds in \eqref{eq:master} give the
\(O(\gamma^3\lgam)\) error. Finally, \eqref{eq:weighted} gives
the stated window estimate.

For the scalar cutoff example following \eqref{eq:scalar}, the
bound can also be taken uniform over a small fixed interval of amplitudes.
Fix \(a>0\) and choose \(\mu=a/2,\ L=3a/2\). With unit random signs
the support radii from Lemma~\ref{lem:box} are then \(6\) and \(14/a+1\).
Take an even smooth compact cutoff equal to one on the model ball. For
the gradient \(g_\delta(y)=ay+\delta\chi(y)y^3/6\), choose
\(\delta_*>0\) so that
\(\delta_*\sup_y |(\chi(y)y^3/6)'|\le a/2\).
The common derivative bounds through order five for the gradients,
the common support, and the common contraction give a single remainder
constant throughout \(|\delta|\le\delta_*\). For each fixed nonzero
\(\delta\) the sign of the covariance difference is eventually that of
\(\delta\). An amplitude approaching zero can require smaller steps.

\section{The singular quadratic endpoint}\label{app:singular}

As \(\lambda\) tends to zero, the model relaxes in a bounded number
of rounds while the controls evolve on the scale \(1/\lambda\).
A change of variables separates the two components in the proof of
Theorem~\ref{thm:singular} and yields the scalar transition law of
Theorem~\ref{thm:cross}. Constants here may depend on the fixed
quadratic data, including the step size.

\subsection{Eliminating the fast drift}

Let \(y=x-x^\star,\ \eta_c=\xi_c-\xi_c^\star\), and use the client
projection \((\mathcal P v)_c=v_c-\avg{v_i}\).
Define \(\mathcal D=\diag(\mathcal D_1,\ldots,\mathcal D_N)\),
\(\mathcal G y=(\mathcal D_cA_c y)_c\) and the following maps acting on the
zero-sum control subspace or the model space as appropriate,
\[
 B\eta=\avg{\mathcal D_c\eta_c},\quad
 J=\frac{\mathcal P\mathcal G}{\gamma H},\quad
 V=\frac{\mathcal P\mathcal D}{\gamma H},\quad
 n_t=\frac{\mathcal P\omega_t}{\gamma H},\quad \bar\omega_t=\avg{\omega_{c,t}}.
\]
Here \(\omega_t=(\omega_{c,t})_c\) is from \eqref{eq:unroll}.
The centered recursions are
\[
 y_{t+1}=Ry_t-B\eta_t+\bar\omega_t,\qquad
 \eta_{t+1}=\eta_t-\lambda(Jy_t+V\eta_t)+\lambda n_t.
\]
The term \(-\lambda Jy_t\) couples the slow control directly to
the fast model. To remove it, take \(K_0=I-R\) and \(L_s=JK_0^{-1}\),
so that \(L_sK_0=J\). With \(S=V-L_sB\) and
\(\zeta_t=n_t-L_s\bar\omega_t\), the transformed variable
\(r_t=\eta_t-\lambda L_s y_t\) satisfies
\begin{equation}\label{eq:slow}
 \begin{aligned}
 r_{t+1}&=(I-\lambda S)r_t-\lambda^2 SL_s y_t+\lambda\zeta_t,\\
 y_{t+1}&=(R-\lambda BL_s)y_t-Br_t+\bar\omega_t.
 \end{aligned}
\end{equation}
In the first equation the remaining forcing from \(y_t\) is
proportional to \(\lambda^2\).

Use the average client norm of Appendix~\ref{app:basic}. Since
\(\norm{P_c^h-I}\le h\gamma L\),
\(\norm{\mathcal D_c-\gamma HI}\le J_0\gamma^2\). On zero-sum controls this gives
\(\norm B\le J_0\gamma^2\) and \(\norm{V-I}\le L(H-1)\gamma\).
Also \(\norm{K_0^{-1}}\le1/(\mu\gamma)\) and \(\norm J\le2L\).
Consequently
\[
 \norm{S-I}\le L(H-1+w_0)\gamma\le\tfrac12,\qquad
 \norm{I-\lambda S}\le1-\lambda/2 .
\]
These bounds follow from \eqref{eq:stable} even when \(S\) is
nonsymmetric. In the second equation \(\norm R<1\) at fixed
\(\gamma\), so \(\norm{R-\lambda BL_s}\le q_f<1\) for all sufficiently
small \(\lambda\).

\subsection{Concentration, coupling, and the two orders of limits}

In stationarity put \(U_\lambda=\norm{r_t}_{L^2}\),
\(Y_\lambda=\norm{y_t}_{L^2}\). The first equation of
\eqref{eq:slow} filters independent centered \(\zeta_t\)'s.
Its noise part has squared \(L^2\) norm bounded by
\(K\lambda^2\sum_{j\ge0}(1-\lambda/2)^{2j}\le K\lambda\), using norm
equivalence at fixed \(N,d\). The other forcing is bounded by summing
absolute norms. The second equation then gives
\[
 U_\lambda\le K\sqrt\lambda+K\lambda Y_\lambda,\qquad
 Y_\lambda\le K(1+U_\lambda).
\]
Absorption for small \(\lambda\) yields \(Y_\lambda=O(1)\) and
\(U_\lambda=O(\sqrt\lambda)\), hence \(\norm{\eta_t}_{L^2}=O(\sqrt\lambda)\).
Couple to the stationary frozen model \(y_{t+1}^{\rm fr}=Ry_t^{\rm fr}+\bar\omega_t\)
on the same past. Their difference is a stable filter of \(-B\eta_t\),
so its \(L^2\) norm is \(O(\sqrt\lambda)\). This coupling proves
\eqref{eq:selection}.

The first limit in \eqref{eq:order} follows from
Theorem~\ref{thm:invar}. For the reverse order, fix \(T\).
The coupling just constructed gives \(L^2\) convergence of the
stationary average to the selected frozen average. A deterministic
start fixed across gains selects its own initial controls by continuity
of the finite sequence of affine updates. Since the covariance
\(\Omega_0\) in \eqref{eq:omega0} is independent of the fixed controls,
letting \(T\to\infty\) gives the same limit for both starts.

For the joint limit, the two endpoints in \eqref{eq:boundary} must
be controlled simultaneously. In stationarity,
\begin{equation}\label{eq:uniformboundary}
 \bignorm{\frac{\mathcal Z_T-\mathcal Z_0}{\sqrt T}}_{L^2}
       \le K\{T^{-1/2}+(\lambda T)^{-1/2}\}.
\end{equation}
This follows because each control endpoint differs from the same ideal value by
\(O_{L^2}(\sqrt\lambda)\). The normalized innovation sum has bounded
second moment independent of the gain, so its cross terms with this
boundary vanish when \(\lambda T\to\infty\). This proves
Theorem~\ref{thm:singular}.

\subsection{The scalar crossover calculation}\label{app:cross}

For the benchmark, let \(p=(1,0)^\top,\ L_k=\sum_{j=0}^{k-1}F_\lambda^j\)
and let \(\Sigma_{\rm init}\) be the covariance of a start independent
of future inputs. Summing the state recursion gives the exact identity
\begin{equation}\label{eq:finitecross}
 T\Var(\xa^\lambda)=
 \frac{p^\top L_T\Sigma_{\rm init} L_T^\top p}T+
 \frac1T\sum_{k=1}^{T-1}p^\top L_k Q_\lambda L_k^\top p.
\end{equation}
The first term vanishes for the zero start. In stationarity,
\(\Sigma_{\rm init}\) solves the discrete Lyapunov equation.
To track how this initial contribution changes as the gain vanishes,
write \(\eta_t=\xi_{1,t}\) and specialize the preceding transformation
using
\[
 K_0=11/16,\quad k_0=1/11,\quad S=35/44,\quad q=1-\lambda S,\quad
 v_t=\bar\omega_t/K_0,\quad \zeta_t=n_t+8\bar\omega_t/11 .
\]
Straight substitution into \eqref{eq:benchmark} gives
\(r_t=\eta_t+8\lambda x_t/11\) and
\begin{equation}\label{eq:scalartrans}
 \begin{aligned}
 \sqrt T\,\xa^\lambda&=\frac1{\sqrt T}\sum_{t<T}(v_t-k_0\eta_t)
                          -\frac{x_T-x_0}{K_0\sqrt T},\\
 r_{t+1}&=q r_t+\lambda\zeta_t+(8S/11)\lambda^2x_t,\\
 x_{t+1}&=(5/16+\lambda/22)x_t-r_t/16+\bar\omega_t .
 \end{aligned}
\end{equation}
The covariance entries in \eqref{eq:benchmark} give
\[
 V_v=\Var(v_t)=21/242,\quad V_\zeta=\Var(\zeta_t)=3229/15488,\quad
 C_{v\zeta}=\Cov(v_t,\zeta_t)=8/121 .
\]
Since the fast coefficient satisfies
\(5/16+\lambda/22\le63/176<1\), the estimates for \eqref{eq:slow}
apply with constants independent of the horizon. For the zero
start take suprema over a finite horizon, and for the stationary
start use stationary moments. The resulting bounds on
\(\sup_t\norm{r_t}_{L^2}\) and \(\sup_t\norm{x_t}_{L^2}\) are
\(K\sqrt\lambda+K\lambda\sup_t\norm{x_t}_{L^2}\) and
\(K(1+\sup_t\norm{r_t}_{L^2})\), respectively. Substitution gives
\(\sup_t\norm{x_t}_{L^2}\le K\) and
\(\sup_t\norm{\eta_t}_{L^2}\le K\sqrt\lambda\).

Let \(\tilde r_{t+1}=q\tilde r_t+\lambda\zeta_t\), using the same past
for a stationary start and the same zero initial state otherwise.
Summing the omitted forcing in \eqref{eq:scalartrans} gives
\(\sup_t\norm{\eta_t-\tilde r_t}_{L^2}\le K\lambda\).
Thus for \(U_T=T^{-1/2}\sum_{t<T}(v_t-k_0\tilde r_t)\),
\begin{equation}\label{eq:crossapprox}
 \norm{\sqrt T\,\xa^\lambda-U_T}_{L^2}
       \le K(\lambda\sqrt T+T^{-1/2}).
\end{equation}
Expanding the geometric filter gives
\[
 U_T=\frac1{\sqrt T}\sum_{j=0}^{T-1}
       \left\{v_j-\frac{k_0}S(1-q^{T-1-j})\zeta_j\right\}
        -\frac{k_0(1-q^T)}{\lambda S\sqrt T}\tilde r_0.
\]
Only the last term depends on the initialization. For a stationary
start, \(\tilde r_0\) has variance \(\lambda^2V_\zeta/(1-q^2)\) and is
independent of the subsequent pairs \((v_j,\zeta_j)\). To evaluate
the two contributions to the variance, define
\[
 G_T(u)=\frac{1-u^T}{T(1-u)},\qquad
 A_s=\frac{k_0^2V_\zeta}{S^2}=\frac{3229}{1185800},\qquad
 D_s=\frac{2k_0 C_{v\zeta}}S-A_s=\frac{14691}{1185800}.
\]
The variance of the fresh sum equals
\[
 V_v-\frac{2k_0 C_{v\zeta}}{S}\{1-G_T(q)\}
           +A_s\{1-2G_T(q)+G_T(q^2)\}.
\]
The additional variance from the stationary start is
\(A_s(1-q^T)^2/[T(1-q^2)]\).

For \(\lambda T\le M\), expanding \(\log q=-\lambda S+O(\lambda^2)\)
and comparing with a Riemann integral gives
\(G_T(q)=g_0(S\lambda T)+O_M(\lambda+T^{-1})\), with the corresponding
estimate for \(q^2\) and \(2S\lambda T\). The exponent error accumulates
to at most \(KT\lambda^2\le K_M\lambda\), while the derivative of the
integrand is bounded in terms of \(M\). Writing the initial contribution
as \(A_s\lambda T S^2G_T(q)^2/(2S-\lambda S^2)\) keeps this approximation
uniform down to zero. As \(S\lambda T\to\vartheta=35s/44\), the
initial contribution tends to \(A_s(1-e^{-\vartheta})^2/(2\vartheta)\).
The identity \(g_0(2\vartheta)+(1-e^{-\vartheta})^2/(2\vartheta)=g_0(\vartheta)\) and
\(V_v-D_s=\Omega_+\) now give \eqref{eq:curves}.
The variances of \(U_T\) are bounded, so \eqref{eq:crossapprox}
and Cauchy--Schwarz give the finite-\(M\) error in Theorem~\ref{thm:cross}.

When \(\lambda T\to\infty\), \eqref{eq:uniformboundary} and the
moment estimates for both starts give convergence to \(\Omega_+\).
Conversely, every finite \(s>0\) leaves a positive gap, since
\[
 \Phi_{\ze}(s)-\Omega_+
     =g_0(\vartheta)\{D_s-\tfrac12 A_s(1-e^{-\vartheta})\}>0.
\]
The stationary curve exceeds the zero-start curve by the positive
initial term and is strictly decreasing since
\(g_0(\vartheta)=\int_0^1e^{-\vartheta u}\dif u\). The zero-start curve is the integral
over \(0\le u\le1\) of
\[
 V_v-(D_s+A_s)(1-e^{-\vartheta u})+A_s(1-e^{-\vartheta u})^2.
\]
Since \(D_s>A_s>0\), this integral also decreases strictly. Both
curves thus exceed \(\Omega_+\) at every finite \(s\), including
\(s=0\). If \(\lambda T\) fails to diverge, a subsequence with finite
limit contradicts convergence to \(\Omega_+\).

\paragraph{Opposite endpoint ordering.}
With \(A_1=1,\ A_2=11/10,\ \gamma=9/10\), direct local unrolling yields
\[
 F_\lambda=\begin{pmatrix}
 101/20000&-81/2000\\11\lambda/4000&1-211\lambda/400
 \end{pmatrix}.
\]
The three Jury quantities in the order used in Section~\ref{sec:quad} are
\(209979\lambda/400000,\ 20101/10000-212021\lambda/400000\), and
\(19899/20000+1021\lambda/400000\), all positive on \((0,1]\).
Since both \(\mathcal D_c=\gamma(2-\gamma A_c)\) are positive, we can apply
\eqref{eq:omega+} and \eqref{eq:omega0} to obtain
\[
 \Omega_+=\frac{224042200}{544335561}\approx0.4115884,\qquad
 \Omega_0=\frac{2010100}{4888521}\approx0.4111878.
\]
The positive gain thus gives the larger long-run variance.

\section{Stationary means and affine offsets}\label{app:bias}

The distinction between the two estimates in
Proposition~\ref{prop:means} lies in when we approximate the mean
of the centralized process \(z\). Its value enters each individual
bias, but cancels exactly in the difference between two gains.
We keep it separate until the final step. The contraction used to
construct each stationary path depends on the gain, while the
estimates below hold uniformly over \(0<\lambda\le1\).

\subsection{Mean of the centralized process}

For the stationary phase process in \eqref{eq:z}, let
\(Z_2=\E zz^\top\) and \(Z_3=\E z^{\otimes3}\). Stationarity gives
\(A\E z=-\E m(z)\), so the quadratic bound on \(m\) and
Lemma~\ref{lem:amp} imply \(\norm{\E z}\le K\gamma/N\).
To determine the coefficient of this term, we need the cancellation
in the signed third moment that an absolute moment bound would lose.
More precisely, we show
\begin{equation}\label{eq:zmom}
 \norm{Z_3}\le K\gamma^2/N^2,\qquad
 Z_2=\frac{\gamma}N S_C+O(\gamma^2/N).
\end{equation}
For \(Z_3\), expand the third tensor power of the stationary update
\(F_g(z)-\gamma\eb\). Replacing \(F_g(z)\) by \(Pz\) in the pure drift
term costs at most \(K\gamma\E\norm z^4\), since their difference is
\(-\gamma m(z)\). Terms with one noise factor vanish by centering.
Those with two factors are bounded by
\(K\gamma^2\norm{\E F_g(z)}/N\) by independence, with
\(\E F_g(z)=\E z\). For the term with three factors,
\(\E\eb^{\otimes3}=N^{-3}\sum_c\E\varepsilon_c^{\otimes3}=O(N^{-2})\).
It follows that
\[
 \norm{(I-P^{\otimes3})Z_3}
   \le K\{\gamma(\gamma/N)^2+\gamma^2(\gamma/N)/N+\gamma^3/N^2\}.
\]
The inverse norm is at most \((1-\rho^3)^{-1}\), proving the first
claim. Next \(\E[z\,m(z)^\top]=O(\gamma^2/N^2)\) by the quadratic
Taylor polynomial of \(m\), the signed third moment, and the fourth
absolute moment. Expanding the second moment consequently gives
\[
 Z_2=P Z_2P^\top+\gamma^2 C/N+O(\gamma^3/N^2).
\]
After division by \(\gamma\),
\(AZ_2+Z_2A=\gamma C/N+\gamma A Z_2 A+O(\gamma^2/N^2)\).
The Lyapunov inverse \(U\mapsto\int_0^\infty e^{-As}Ue^{-As}\dif s\)
is bounded by \(1/(2\mu)\). This proves the second claim.
Expanding \(\E m(z)\) through cubic order with a fourth-order remainder
now gives
\begin{equation}\label{eq:zmean}
 \E z=-\tfrac12 A^{-1}\cT[Z_2]+O(\gamma^2/N^2)
       =(\gamma/N)B_{11}+O(\gamma^2/N).
\end{equation}

\subsection{The phase dispersion determines the additional mean}

The local contribution to the bias is the expected displacement
from \(z\) at the beginning of a round. Let
\(d_{t,h}^\lambda=Y^\lambda_{t,h}-z_{tH+h}\). By \eqref{eq:amp1},
\(\norm{d_{t,h}^\lambda}\le K\gamma^2\) pathwise, and subtracting
the two phase recursions bounds each successive change by
\(K\gamma^3\). Since the expected displacements at the beginning
and end agree in stationarity, summing over a round yields
\[
 0=\frac1H\sum_{h<H}\E\{g(Y_h^\lambda)-g(z_{tH+h})
                         +\mathcal J_g(Y_h^\lambda,w_h^\lambda)\}.
\]
In the first difference, the integral mean-value formula gives
\(\norm{g(Y)-g(z)-A(Y-z)}\le K(\norm z+\norm{Y-z})\norm{Y-z}\).
For the Jensen difference, Taylor expansion gives
\(\cT[Q_h^\lambda]/2+O(\gamma^2(\norm{Y_h^\lambda}+\gamma))\).
Using the within-round displacement bound in the linear term yields
\begin{equation}\label{eq:phasebias}
 b_\lambda-\E z
 =-\frac1{2H}A^{-1}\sum_{h<H}\cT[\E Q_h^\lambda]
                  +O(\gamma^2\sqrt{\gamma/N}+\gamma^3).
\end{equation}
Because \eqref{eq:werr} holds uniformly over positive gains, we can
replace \(Q_h^\lambda\) by \(Q_h^{\lambda,0}\) at cost \(O(\gamma^3)\).
For FedAvg the reference control is identically zero. In either case,
the independence of the fresh noise from the old control and
\eqref{eq:controlcov} give
\begin{equation}\label{eq:phaseq}
 \E Q_h^\lambda
 =\gamma^2(1-1/N)\left(h+\frac{h^2}H\kappa_\lambda\right)C+O(\gamma^3).
\end{equation}
In detail, the fresh contribution is
\(\gamma^2(1-1/N)\sum_{j=1}^h P^{h-j}C(P^{h-j})^\top\), and the old
control contributes \(\gamma^2 S_h V_\lambda S_h^\top\), with zero cross
terms. The local and control coefficients follow from
\[
 \frac1{2H}\sum_{h<H}h=\frac{H-1}4,\qquad
 \frac1{2H^2}\sum_{h<H}h^2=\frac{(H-1)(2H-1)}{12H}.
\]
Thus
\begin{equation}\label{eq:exactcommon}
 b_\lambda=\E z+\gamma^2(1-1/N)B_\lambda
            +O(\gamma^2\sqrt{\gamma/N}+\gamma^3).
\end{equation}
Subtracting \eqref{eq:exactcommon} at two gains cancels \(\E z\)
and \(B_{\rm loc}\) exactly, leaving the factor \(1-1/N\) in
\eqref{eq:refmean}. For a single gain, inserting \eqref{eq:zmean}
and using \(2\sqrt{\gamma/N}\le\gamma+1/N\) absorbs
\(\gamma^2 B_\lambda/N\) into the remainder of \eqref{eq:individual}.

\subsection{FedAvg with affine offsets}

The translation of positive-gain controls in Section~\ref{sec:means}
preserves zero sum. For the translated FedAvg dynamics the controls
are fixed at \(a_c\). With uniformly bounded offsets, the model ball
and disagreement proof in Lemma~\ref{lem:box} hold with a larger fixed
radius. The model-only fixed-control map is \(\rho^H\)-contractive,
and the zero sum of the offsets gives precisely \eqref{eq:phase}.
Therefore the derivation of \eqref{eq:phasebias} still applies.
The linearized phase disagreement for these controls is
\[
 w_{c,h}^0=-\gamma S_h a_c-\gamma\sum_{j=1}^hP^{h-j}e_{c,j}.
\]
The last sum in the disagreement equation of \eqref{eq:filters}
changes this by \(O(\gamma^2)\) pathwise. In the scalar setting the
expected squared disagreement is therefore
\[
 \E Q_h^{\rm aff,\FA}
    =\gamma^2\{h^2 \Sigma_a+h(1-1/N)\sigma^2\}+O(\gamma^3).
\]
Substitute this expression and \eqref{eq:phaseq} for the controlled
chain into \eqref{eq:phasebias}. The centralized mean and the terms
linear in \(h\) cancel. Summing the remaining \(h^2\) terms gives
\eqref{eq:aff}.

\section{Proof of the window covariance and Gaussian limit}\label{app:windows}

For \(T\gamma\to\infty\), the standard deviation of the average can
be much smaller than that of a single iterate. We therefore compare
the centered averages directly in \(L^2\). The same estimate transfers
both the covariance formula and the Gaussian limit from the linear
process to the nonlinear one.

\subsection{Uniform approximation by the linear window}

Use the sharper bound \(u a\) for \(F^\lambda\) from the proof of
Lemma~\ref{lem:influence}, where \(u=\sqrt{\gamma/N}+\gamma\).
The same argument for \(\FA\) uses \(d_{\xi}=0\) in the model estimate,
zero controls at all times, and the same invariant support.
From \eqref{eq:filters} we obtain the \(L^2\) replacement bound
\(K u(a*a)\) for \(x^\lambda-X\). Since \(\rone a\le K\) and
\(|a|_2\le K\sqrt\gamma\), its sum is \(O(u)\) and its \(\ell^2\) norm
is at most \(K u\sqrt\gamma\). For the reference \(X\) the same orders
hold without \(u\). Apply \eqref{eq:young} to each average,
using \(\min(\gamma/N,1/(NT))\le2v\). With
\(\bar X_T=T^{-1}\sum_{t<T}X_t\),
\begin{equation}\label{eq:l2clt}
 \norm{\xa^\lambda-b_\lambda-\bar X_T}_{L^2}\le Ku\sqrt v,\qquad
 \norm{\bar X_T}_{L^2}\le K\sqrt v .
\end{equation}
Expanding the covariance difference and applying Cauchy--Schwarz gives
\(\norm{\Cov(\xa^\lambda)-\Cov(\bar X_T)}\le Kuv\).

\subsection{Exact quadratic covariance and quadrature}

The stationary covariance of a single linear iterate is
\[
 \Gamma=\frac{\gamma^2}N\sum_{l\ge0}P^l C(P^l)^\top .
\]
This series follows from the round filter in \eqref{eq:ref}, which
groups the nonnegative powers of \(P\) into blocks of length \(H\).
In an orthonormal eigenbasis of \(A\) with eigenvalues \(a_i\),
\begin{equation}\label{eq:gamma}
 \frac N\gamma\Gamma_{ij}=\frac{C_{ij}}{a_i+a_j-\gamma a_i a_j}
                 =(S_C)_{ij}+O(\gamma).
\end{equation}
For lag \(k\ge0\) the reference cross covariance is \(\Gamma R^k\).
The exact weighted sum is therefore
\[
 NT\Cov(\bar X_T)=N\Gamma+
    N\sum_{k=1}^{T-1}(1-k/T)(\Gamma R^k+R^k\Gamma).
\]
By scalar Taylor expansion of \(\log(1-\gamma a_i)\) in the eigenbasis,
\(\norm{R^k-e^{-HA\gamma k}}\le K\gamma^2 k e^{-c\gamma k}
 \le K\gamma e^{-c'\gamma k}\) with \(c,c'>0\).
Summing these errors and those in \eqref{eq:gamma} costs at most
\(K\gamma^2\min(T,1/\gamma)=K\gamma\min(\tau,1)\). What remains is
\begin{equation}\label{eq:trapezoid}
 \gamma S_C+\gamma\sum_{k=1}^{T-1}(1-k/T)
       \{S_Ce^{-HA\gamma k}+e^{-HA\gamma k}S_C\}.
\end{equation}

This is the trapezoidal sum for \eqref{eq:phi}, even when \(T=1\).
The slope of \(w(r)=1-r/\tau\) grows as \(\tau\) decreases, so we
interpolate \(w\) exactly and estimate only the variation of
\(G(r)=S_Ce^{-HAr}+e^{-HAr}S_C\). On a grid interval \([a,b]\)
of length \(\gamma\), write \(r=(1-t)a+tb\). Since
\(w(r)=(1-t)w(a)+tw(b)\), the difference between \(w(r)G(r)\)
and the linear interpolant of \(wG\) is bounded by
\[
 (1-t)w(a)\norm{G(r)-G(a)}+tw(b)\norm{G(r)-G(b)}
       \le K\gamma e^{-ca} w(r).
\]
Integrating over the grid intervals and adding the preceding
approximation errors gives
\[
 \norm{NT\Cov(\bar X_T)-\Sigma_0(\tau)}
       \le K\gamma\min(\tau,1).
\]
Since \(NTv=\tau/(1+\tau)\) is comparable to \(\min(\tau,1)\),
division by \(NTv\) leaves an \(O(\gamma)\) error even on short
windows. Combining this estimate with \eqref{eq:l2clt} proves the
first bound in \eqref{eq:leading}.

Continuity at zero follows from \(G(0)=2S_C\). At infinity, dominated
convergence and the Lyapunov equation yield
\[
 \int_0^\infty G(r)\dif r
   =\frac1H(S_CA^{-1}+A^{-1}S_C)=L_* .
\]
The covariance approximation along sequences with a prescribed limiting
\(T\gamma\) also establishes positive semidefiniteness of \(\Sigma\).
At each fixed small step, the absolute lag bounds imply
\(T\Cov(\xa^\lambda)\to\Omega_\lambda\). Taking \(T\to\infty\) in the
first bound after multiplying by \(NT\) gives the second bound of
\eqref{eq:leading}.

\subsection{A triangular array over client, round, and phase}

Fix a sequence with \(T\gamma\to\tau_0\). The covariance limit
has already been identified. For the Gaussian limit it remains to
control the largest contribution from an individual innovation.
The coefficient of \(\varepsilon_{c,s,j}\) in the reference average is
\[
 W_{s,j,T}=-\frac{\gamma}{NT}
       \sum_{\substack{0\le t<T\\ t>s}} R^{t-s-1}U_j.
\]
The sum of these consecutive powers has norm at most
\(K\min(T,1/\gamma)\). Thus \(\sup_{s,j}\norm{W_{s,j,T}}\le Kv\).
After normalizing by \(\sqrt v\), every summand has norm at most
\(K\sqrt v\to0\). The covariance of the normalized sum converges to
\(\Sigma(\tau_0)\) by the preceding approximation and continuity.

Fix a direction and project the normalized sum onto it. Geometric
decay for each fixed set of parameters allows us to truncate the
negative times in row \(n\) so that the omitted variance is at most
\(1/n\). If the limiting variance is positive, the uniform bound on
the summands verifies Lindeberg's condition for the finite row, and
the Lindeberg--Feller theorem gives the Gaussian limit. If it is zero,
the projection converges to zero in \(L^2\). Since the discarded part
also vanishes in \(L^2\), the Cram\'er--Wold criterion gives the vector
limit for \(\bar X_T/\sqrt v\). Finally, \(u\to0\) uniformly in \(N\),
so \eqref{eq:l2clt} transfers this limit to the centered nonlinear
average, proving \eqref{eq:clt}.

\section{Further comparisons and analytical checks}\label{app:checks}

\subsection{Exact scalar derivatives at a quadratic objective}\label{app:sens}

The scalar expression \eqref{eq:scalar} separates a term linear
in \(t_4\) from one proportional to \(t_3\bar m_3\). We can recover
both by differentiating the stationary covariance at a quadratic
objective while keeping the step size fixed.

Take \(d=1,\ C=\sigma^2,\ g_\delta(y)=ay+\delta\psi_p(y)\), with
\(a>0\) and \(p=2,3\). Choose the radii in Lemma~\ref{lem:box} for
\(\mu=a/2,\ L=3a/2\), then put \(\psi_p(y)=\chi(y)y^p/p!\) with a
smooth compact cutoff equal to one throughout the invariant model ball.
Choose \(|\delta|\) small enough that \(|\delta|\sup|\psi_p'|\le a/2\).
For gains in \([\lambda_*,1]\) and sufficiently small steps, write
\(r=P^H,\ P=1-a\gamma\), with \(S_h,U_j,W_h,R_\lambda\) as in
Appendix~\ref{app:filters}. Define
\[
 \mathfrak D_p=\left.\frac{d}{d\delta}
        (\Omega_\alpha(\delta)-\Omega_\beta(\delta))\right|_{\delta=0},
 \qquad \bar\zeta_4=\avg{\E\varepsilon_c^4-3\sigma^4}.
\]
Write the three geometric factors as
\[
 K_\lambda^{(2)}=\frac{(\lambda/H)^2}{1-R_\lambda^2},\quad
 J_\lambda^{(2)}=\frac{(\lambda/H)^2}{1-rR_\lambda^2},\quad
 K_\lambda^{(3)}=\frac{(\lambda/H)^3}{1-R_\lambda^3}.
\]

\paragraph{Differentiation at a fixed step.}
Fix the step size, gain, and client count. The round map \(F\)
contracts at a rate \(q<1\) uniform over the indicated interval of
\(\delta\). Its state derivative and
parameter derivative are bounded and Lipschitz on the invariant set.
Finite-past derivatives satisfy the tangent recursion
\(u^+=D_{\rm state}F\,u+\partial_\delta F\), hence their norms are
bounded by \(K/(1-q)\). Two pullbacks with at least \(n\) shared rounds
differ in state by \(Kq^n\). Iterating the difference of their tangent
equations bounds the tangent difference by \(K(q^n+nq^{n-1})\).
Uniform convergence of the derivatives on this interval gives
differentiability of the limiting stationary path.

To differentiate the lag sum, replace the past before round zero
by an independent copy and use the same subsequent innovations.
For \(k>0\), the derivative of the lag covariance is the sum of two
covariances with one tangent argument each. The same coupling bounds
its norm by \(K(q^k+kq^{k-1})\). The bound is summable, negative
lags follow by transposition, and the derivative at lag zero is
bounded. We may therefore differentiate the series term by term.

At zero perturbation, the derivative of the controls has zero client
sum. The server tangent \(u_t^\lambda\) thus satisfies
\(u_{t+1}^\lambda=ru_t^\lambda-\gamma\sum_{h<H} W_h\Psi_{p,t,h}^\lambda\),
where \(\Psi_{p,t,h}^\lambda=\avg{\psi_p(Y^0_{t,h}+w_{c,t,h}^{\lambda,0})}\).
Summing the scalar filter gives
\begin{equation}\label{eq:derivative}
 \mathfrak D_p=-\frac{2\gamma}{1-r}
              \sum_{h<H} W_h\calS(X,\Delta\Psi_{p,h}).
\end{equation}

\paragraph{Quadratic perturbation of the gradient.}
Here \(\Delta\Psi_{2,h}=\Delta Q_h^0/2\).
In \eqref{eq:third} take the scalar contraction with unit
third derivative. The summed past squared weights before projection are
\(\gamma^2 S_h^2U_j^2 K_\lambda^{(2)}\).
The server gain for input \(j\) is \(-\gamma U_j/[N(1-r)]\).
Substitution gives the exact formula
\begin{equation}\label{eq:d2}
 \mathfrak D_2=
 \frac{\gamma^4\bar m_3(1-1/N)}{N(1-r)^2}\Delta K^{(2)}
        \left(\sum_{h<H}W_h S_h^2\right)\left(\sum_{j=1}^H U_j^3\right).
\end{equation}
For \(0<P<1\), \(K_\lambda^{(2)}\) is strictly increasing in \(\lambda\),
by factoring \(1-R_\lambda^2\). The sign is therefore the sign of
\((\alpha-\beta)\bar m_3\).

\paragraph{Cubic perturbation of the gradient.}
Here \(\Delta\Psi_{3,h}=Y_h^0\Delta Q_h^0/2+\Delta R^{(3),0}_h/6\).
Let \(\widehat L_h=\calS(X,Y^0_h)\) as in \eqref{eq:lhat}.
In scalar notation the exact expressions are
\begin{align*}
 d_j&=-\gamma U_j/[N(1-r)],\qquad
 \widehat L_h=N\sigma^2\sum_{j=1}^H d_j
       (P^h d_j-\gamma\ind_{\{j\le h\}}P^{h-j}/N),\\
 E_h&=\gamma^2 S_h^2(1-1/N)\sigma^2\Delta K^{(2)}
                \sum_{j=1}^H U_j^2,\\
 C_{h,4}&=\frac{\gamma^4\bar\zeta_4(1-1/N)}{N^2(1-r)}
                 P^h S_h^2\Delta J^{(2)}\sum_{j=1}^H U_j^4,\\
 C_{h,3}&=-\frac{\gamma^4\bar\zeta_4(1-1/N)(1-2/N)}{N(1-r)}
                 S_h^3\Delta K^{(3)}\sum_{j=1}^H U_j^4 .
\end{align*}
The last two formulas follow from the fourth-moment decomposition
in Appendix~\ref{app:lrc}. The current weights cancel. For a past label
of lag \(l\), the \(Y_h^0\) weight is \(-\gamma P^h U_j r^{l-1}/N\)
and a disagreement weight is
\(\gamma S_h(\lambda/H)U_j R_\lambda^{l-1} b_{cr}\).
Multiplying the former by two of the latter and summing over \(l\)
gives \(J_\lambda^{(2)}\). Three disagreement weights instead give
\(K_\lambda^{(3)}\). The server gain \(d_j\) supplies the remaining
factor. The average of \(b_{cr}^3\) over \(c\) is
\((1-1/N)(1-2/N)/N\), by separating \(c=r\).
Only the \(XY_h^0\) pairing survives in the first product, and all
pairings vanish in the second. Substitution into
\eqref{eq:derivative} yields
\begin{equation}\label{eq:d3}
 \mathfrak D_3=-\frac{\gamma}{1-r}\sum_{h<H}W_h
             (\widehat L_h E_h+C_{h,4}+C_{h,3}/3).
\end{equation}
Using \(1-r=Ha\gamma+O(\gamma^2)\), \(S_h=h+O(\gamma)\),
\(K_\lambda^{(2)}=\kappa_\lambda/H^2+O(\gamma)\) and the bounded
remaining geometric factors in \eqref{eq:d2} and
\eqref{eq:d3} yields
\[
 \mathfrak D_2=\frac{2\gamma^2 q_N\bar m_3}{NHa^2}+O(\gamma^3/N),
 \qquad
 \mathfrak D_3=-\frac{2\gamma^2 q_N\sigma^4}{NHa^3}+O(\gamma^3/N).
\]
These derivatives at the quadratic objective recover the linear terms
in \eqref{eq:scalar}. The two calculations take different limits.
Here we differentiate at fixed step size, whereas the expansion in
\eqref{eq:scalar} holds the objective fixed as \(\gamma\) tends to zero.

\subsection{Tracking a constant offset}\label{app:tracking}

For \(g_c(y)=ay+a_c\) with zero-sum scalar offsets, write
\(\Sigma_a=\avg{a_c^2}\) as in \eqref{eq:aff}. The translated
controls \(u_c=\xi_c+a_c\) are the residuals relative to the ideal
correction. Suppose \(0<a\gamma<1\) and define
\[
 \bar P_H=H^{-1}\sum_{h<H}P^h,\quad r_\lambda=1-\lambda \bar P_H,\quad
 v_H=\frac{(1-1/N)\sigma^2}{H^2}\sum_{h<H}P^{2h},\qquad P=1-a\gamma.
\]
By the linear control filter,
\(u_c^+=r_\lambda u_c-(\lambda/H)\sum_j P^{H-j}e_{c,j}\).
With zero physical controls at initialization,
\begin{equation}\label{eq:tracking}
 \avg{\E u_{c,t}^2}
   =r_\lambda^{2t}\Sigma_a+(1-r_\lambda^{2t})Q_\lambda,\qquad
 Q_\lambda=\frac{\lambda v_H}{\bar P_H(2-\lambda \bar P_H)} .
\end{equation}
The two terms in \eqref{eq:tracking} follow by iterating the second
moment, using independence of the old control and the innovation.
They correspond to two competing effects. For \(v_H>0\), lowering the
gain reduces the stationary residual \(Q_\lambda\) but increases
\(r_\lambda\), slowing the decay of the initial offset. For
\(0<\lambda<1\), the residual error is smaller than at unit gain
whenever
\((|\Sigma_a-Q_\lambda|+|\Sigma_a-Q_1|)r_\lambda^{2t}<Q_1-Q_\lambda\).
For instance, at \(H=2,\ a\gamma=1/20,\ \lambda=1/2\), the exact
control variance ratio is \(Q_\lambda/Q_1=41/121\), close to its
small-step limit \(1/3\). The server paths still coincide because
the clients share a quadratic Hessian.

For a varying target, define
\(d_c(x)=g_c(x)-\avg{g_i(x)}\) and \(u_c=\xi_c+d_c(x)\).
The update \eqref{eq:refresh} gives
\[
 u_c^+=(1-\lambda)u_c-\lambda\{G_c-d_c(x)+E_c\}
                                 +d_c(x^+)-d_c(x).
\]
For the constant offsets in \eqref{eq:tracking}, the last term vanishes.
When the target moves with the server, the same term has norm at most
\(\delta\norm{x^+-x}\) provided \(\sup_y\norm{Dd_c(y)}\le\delta\).

\subsection{Perturbing a common Hessian}\label{app:perturb}

To quantify the accuracy of the affine approximation to the stationary
mean, consider \(f_c(y)=f(y)+a_c^\top y+r_c(y)\) with uniformly bounded
zero-sum offsets. Suppose \(r_c\in C^2\), \(\avg{r_c(y)}=0\) for all \(y\),
\(\nabla r_c(0)=0\), and \(\sup_y\norm{D^2r_c(y)}\le\delta\le\mu/2\).
Couple this recursion to its affine counterpart (\(r_c=0\)) using
identical bounded deterministic starts and common noise. For all
sufficiently small \(\gamma\), uniformly in \(N\), \(\delta\), and
the positive gain, we have
\begin{equation}\label{eq:perturb}
 \sup_t\norm{x_t^\delta-x_t^{\rm aff}}\le K\gamma\delta,\qquad
 \sup_t\avg{\norm{\xi_{c,t}^\delta-\xi_{c,t}^{\rm aff}}}\le K\delta .
\end{equation}

Both systems have Hessian bounds \(m_0=\mu/2\) and
\(L_0=L+\mu/2\). The reference trajectory is uniformly bounded
by the translated version of Lemma~\ref{lem:box}, increasing the two
radii to include its start. Compare one perturbed round to an affine
round from the same reference state. At phase \(h\) the local displacement
between the two runs is at most \(Kh\gamma\delta\), by contractivity
and \(\norm{\nabla r_c(y)}\le\delta\norm y\) on the reference trajectory.
The average of the perturbing gradients at the common start is zero,
and the reference moves by at most \(Kh\gamma\). Consequently their
average at phase \(h\) on the reference path is bounded by
\(Kh\gamma\delta\). The additional change due to the displacement of
the paths is bounded by \(L_0 Kh\gamma\delta\).
Averaging the endpoint difference thus costs \(K\gamma^2\delta\) for
the model and at most \(K\lambda\delta\) for the refreshed controls.

Insert this one-round comparison in \eqref{eq:pair}, now with
\(m_0,L_0\). Take the suprema \(d_{x,*},d_{\xi,*}\) of the two distances over any
finite horizon. Geometric summation, using \(L_0(H-1)\gamma\le1/2\),
gives \(d_{x,*}\le K\gamma(d_{\xi,*}+\delta)\) and
\(d_{\xi,*}\le4L_0d_{x,*}+K\delta\). Substitution allows the
\(O(\gamma)d_{x,*}\) term to be absorbed on the left for small
\(\gamma\). Letting the horizon grow proves \eqref{eq:perturb}.

For each fixed set of parameters, Lemma~\ref{lem:contract} and bounded
noise give an invariant ball in the weighted distance. Its radius follows
by summing the contraction bound for the image of the origin. The pullback
argument then gives convergence of the means, so \eqref{eq:perturb} bounds
the difference in stationary biases by \(K\gamma\delta\). In particular,
when \(\delta=o(\gamma)\) the two expansions agree up to \(o(\gamma^2)\).

\subsection{Three comparisons for individual server iterates}\label{app:single}

\subsubsection{The bias of a single iterate for large client populations}
Take \(T=1\) and let \(N\gamma^3\to\infty\). For a fixed positive gain,
Theorem~\ref{thm:windows} and Proposition~\ref{prop:means} give
\(\gamma^{-4}\E\norm{x^\lambda}^2\to\norm{B_\lambda}^2\).
To compare with affine FedAvg, take uniformly bounded zero-sum offsets
with \(\Sigma_a=\avg{a_ca_c^\top}=\nu C\). The offsets contribute
\(\gamma^2 h^2\Sigma_a+O(\gamma^3)\) to \eqref{eq:phaseq}, so the matrix
calculation in Appendix~\ref{app:bias} adds
\(-[(H-1)(2H-1)/12]A^{-1}\cT[\Sigma_a]\) to \(B_{\rm loc}\).
The support and replacement estimates for the model-only chain give
centered variance \(O(\gamma/N)=o(\gamma^4)\). All three limiting
squared errors therefore reduce to squared norms of multiples of
\(A^{-1}\cT[C]\). If this vector is nonzero, \(0<\alpha<1\) is fixed,
and \(\nu>\kappa_\alpha/H\), the multiplier for gain \(\alpha\) has
strictly smaller magnitude than those for unit gain and affine FedAvg.

\subsubsection{Cancellation between two bias terms}\label{app:onebias}
Take \(H=2,\ A=\diag(1,4),\ C=I\) and add
\(\delta\chi(y)(y_1^3/6-y_1y_2^2)\) to the quadratic objective, with a
small positive amplitude and cutoff as in Section~\ref{sec:witness}.
Use independent coordinate signs. Then
\(S_C=\diag(1/2,1/8)\), \(\cT[C]=-\delta \mathbf{e}_1\), and
\(\cT[S_C]=\delta \mathbf{e}_1/4\), where \(\mathbf{e}_1\) is the first coordinate vector.
Substituting into \eqref{eq:bs} gives
\(B_{11}=-\delta \mathbf{e}_1/8,\ B_1=3\delta \mathbf{e}_1/8,\ B_{1/2}=7\delta \mathbf{e}_1/24\).
Along \(\gamma=1/(3N)\), \eqref{eq:individual} yields
\[
 b_1=O(\gamma^3),\qquad
 b_{1/2}=-\delta\gamma^2 \mathbf{e}_1/12+O(\gamma^3).
\]
At unit gain the two leading bias terms cancel. Lowering the gain
reduces the magnitude of \(B_\lambda\) but removes this cancellation,
increasing the norm of the full bias.

\subsubsection{A larger stationary variance with the same long-run covariance}\label{app:onevariance}
For the example in the introduction, take \(N=H=2,\ A_1=3/2,\ A_2=1/2\),
and \(\gamma=1/100\), with zero offsets and independent unit random
signs. The transition matrix and innovation covariance of the state
\((x,\xi_1)\) are
\[
 F_\lambda=\begin{pmatrix}
 7841/8000&1/20000\\ -99\lambda/200&1-199\lambda/200
 \end{pmatrix},\qquad
 Q_\lambda=\begin{pmatrix}
 15841/160000000&-99\lambda/4000000\\
 -99\lambda/4000000&15841\lambda^2/64000
 \end{pmatrix}.
\]
These follow by taking the average and scaled difference of the two
endpoints in \eqref{eq:unroll}. The Jury quantities are
\(158403\lambda/8000000,\ 15841/4000-15761597\lambda/8000000\),
and \(159/8000+7801597\lambda/8000000\), positive for \(0<\lambda\le1\).
The stationary state covariance satisfies
\(\Pi_\lambda=F_\lambda\Pi_\lambda F_\lambda^\top+Q_\lambda\).
Solving
\(\operatorname{vec}\Pi_\lambda=(I-F_\lambda\otimes F_\lambda)^{-1}
\operatorname{vec}Q_\lambda\) gives
\[
 \begin{aligned}
 \Var(x^1)&=\frac{33627900936195809}{13383565817103130782}
                   &&\approx0.0025126264,\\
 \Var(x^{1/2})&=\frac{307677071887010827}{122449424771787578346}
                   &&\approx0.0025126870 .
 \end{aligned}
\]
Halving the gain increases the stationary variance by approximately
\(6.05415\cdot10^{-8}\), although both means vanish and the long-run
covariances coincide by Theorem~\ref{thm:invar}.

\subsection{Initialization in the critical regime}\label{app:burn}

Figure~\ref{fig:retune} uses stationary averages. For a common
objective and gains bounded away from zero, we can quantify the effect
of a deterministic start at the critical scale. Couple a uniformly
bounded deterministic start and a stationary start using the same
innovations. After discarding \(T_0\) rounds, denote the
averages of the next \(T\) round starts by \(\bar x_{T_0,T}\) and
\(\bar x^{\rm st}_{T_0,T}\), respectively. The initial model and
maximum control norms bound the initial weighted distance uniformly.
Summing the contraction in Lemma~\ref{lem:contract} gives
\[
 \norm{\bar x_{T_0,T}-\bar x^{\rm st}_{T_0,T}}_{L^2}
    \le\frac{K\rg^{T_0}}{T(1-\rg)}
    \le\frac{K\rg^{T_0}}{T\gamma}.
\]
When \(N\gamma\to p\in(0,\infty)\) and \(NT\gamma^4\to s\in(0,\infty)\),
we have \(T\asymp\gamma^{-3}\). At \(T_0=0\) the bound is of order
\(\gamma^2\), the same scale as the stationary root mean squared error.
Taking \(T_0\gamma\to\infty\) makes the difference \(o_{L^2}(\gamma^2)\),
so Cauchy--Schwarz transfers the normalized MSE limit in \eqref{eq:critical}
to the deterministic start.

\clearpage
\phantomsection

\end{document}